\documentclass[10pt,twocolumn,letterpaper]{article}
\PassOptionsToPackage{table}{xcolor}
\usepackage[pagenumbers]{cvpr}
\makeatletter
\patchcmd{\@maketitle}{\vskip .375in}{\vskip 13.101pt}{}{\PackageError{arxiv}{Title top patch failed}{}}
\patchcmd{\@maketitle}{\vspace*{24pt}}{\vspace*{11pt}}{}{\PackageError{arxiv}{Title gap patch failed}{}}
\patchcmd{\@maketitle}{\vspace*{12pt}}{\vspace*{6pt}}{}{\PackageError{arxiv}{Title bottom patch failed}{}}
\makeatother
\usepackage{subcaption}
\usepackage{booktabs}
\usepackage{multirow}
\usepackage{graphicx}
\usepackage{amssymb}
\usepackage[table]{xcolor}

\definecolor{sh_gray}{rgb}{0.84,0.84,0.84}
\definecolor{sh_gray2}{rgb}{1,0.89,0.75}
\definecolor{color2}{RGB}{235,242,248}
\definecolor{color3}{rgb}{0.95,0.95,0.95}
\definecolor{color4}{rgb}{0.96,0.96,0.86}
\definecolor{color5}{rgb}{0.90,0.90,0.90}
\usepackage{algorithm}
\usepackage{algpseudocode}

\usepackage{tikz}

\definecolor{cvprblue}{rgb}{0.21,0.49,0.74}
\usepackage[breaklinks,colorlinks,allcolors=cvprblue]{hyperref}

\def\confName{CVPR}
\def\confYear{2027}

\title{Closer from Afar: Tackling Texture Smearing\\ in Realistic Portrait Restoration}

\author{
Jue Gong\textsuperscript{1} \quad Zihan Zhou\textsuperscript{1} \quad Kaidi Chen\textsuperscript{1} \quad Jingkai Wang\textsuperscript{1} \quad Zheng Chen\textsuperscript{1} \quad Yulun Zhang\textsuperscript{1,}\thanks{Corresponding author: Yulun Zhang, \href{mailto:yulun100@gmail.com}{\texttt{yulun100@gmail.com}}.}\\
\textsuperscript{1}Shanghai Jiao Tong University
}

\AddToHookNext{shipout/after}{\global\clubpenalties 0}

\begin{document}
\maketitle

\begin{abstract}
To improve visual quality, degraded face images often undergo restoration before reaching users. These operations can reduce visible noise and blur but may leave missing details or introduce texture smearing and artifacts, particularly in smartphone photography with high-magnification digital zoom. Conventional degradation pipelines lack explicit modeling of these restoration-induced effects. To address this gap, we propose CloserFace, a one-step diffusion framework for real-world blind face restoration, trained with restoration-augmented degradations. To reduce information loss in visual prompts, we design dual-granularity visual guidance (DGVG). Global prompts provide facial structure and appearance cues, while local patch prompts preserve fine-grained information for texture reconstruction. An additive reference-conditioning design enables a shared backbone to support restoration with and without references through lightweight routing. We develop a controlled smartphone telephoto acquisition protocol to construct AfarFace, a paired test set under practical imaging and on-device processing conditions. Experiments demonstrate state-of-the-art (SOTA) quantitative performance and superior visual quality on existing benchmarks and AfarFace. CloserFace recovers realistic facial details in distant portraits and real-world degraded images. The code and model will be released at \href{https://github.com/gobunu/CloserFace}{\textnormal{github.com/gobunu/CloserFace}}.
\end{abstract}

\vspace{-3mm}
\section{Introduction}
\label{sec:intro}
\vspace{-1mm}
Blind face restoration (BFR) aims to recover high-quality (HQ) faces from low-quality (LQ) images with unknown degradations. High quality requires the removal of noise and blur and the recovery of natural, realistic facial details. Images can suffer from blur, noise, resolution loss, and compression during capture and transmission. Restoration and enhancement algorithms are widely used to mitigate these degradations~\cite{samsung2024,Hasinoff2016HDR,wang2021gfpgan}. However, cleaner outputs may still lack fine details or exhibit \textbf{texture smearing}, where textures become unnaturally smooth or patchy. Processing may introduce artifacts such as unnatural textures or distorted structures. Thus, further restoration is needed to recover missing details and correct processing artifacts.
\begin{figure}[t]
    \centering
    \setlength{\tabcolsep}{2pt}{\scriptsize
    \begin{tikzpicture}[baseline=(panel.base)]
        \node[inner sep=0pt, outer sep=0pt] (panel) {\begin{tabular}{@{}c@{\hspace{\dimexpr2\tabcolsep+\arrayrulewidth\relax}}c@{}}
        \begin{tabular}[b]{@{}c@{\hspace{2pt}}c@{}}
            \includegraphics[width=0.24\linewidth]{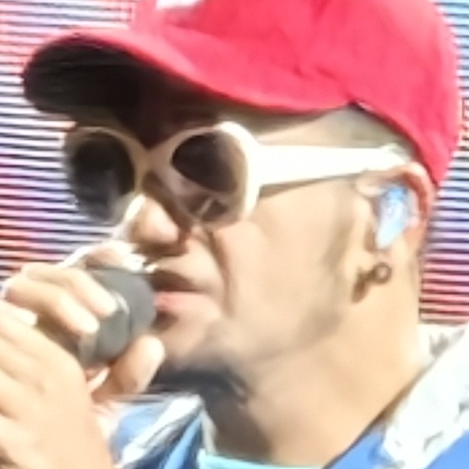} &
            \includegraphics[width=0.24\linewidth]{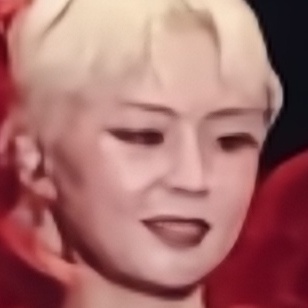} \\[-1pt]
            \multicolumn{2}{c}{Real-world} \\[0.5pt]
            \includegraphics[width=0.24\linewidth]{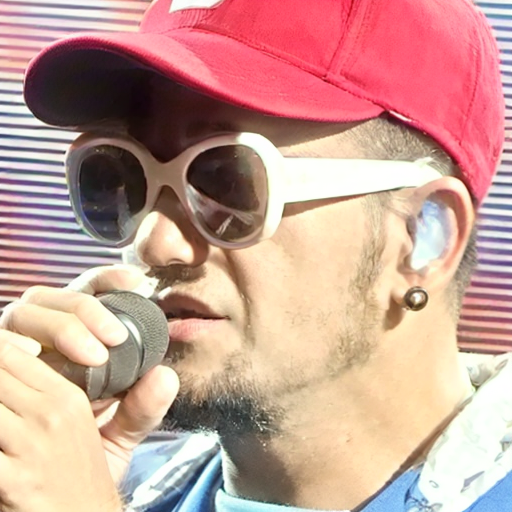} &
            \includegraphics[width=0.24\linewidth]{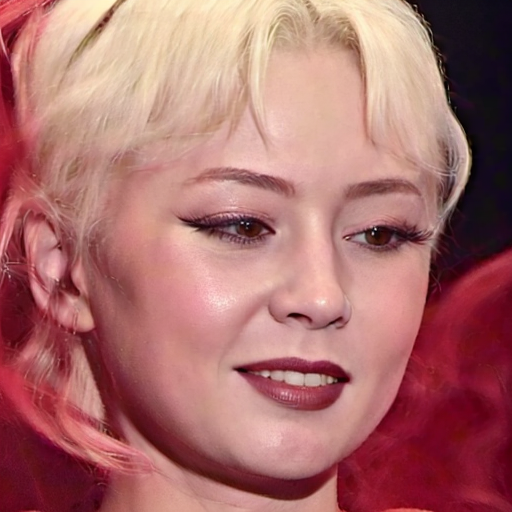} \\[-1pt]
            \multicolumn{2}{c}{CloserFace}
        \end{tabular}
        &
        \begin{tabular}[b]{@{}c@{\hspace{2pt}}c@{}}
            \includegraphics[width=0.24\linewidth]{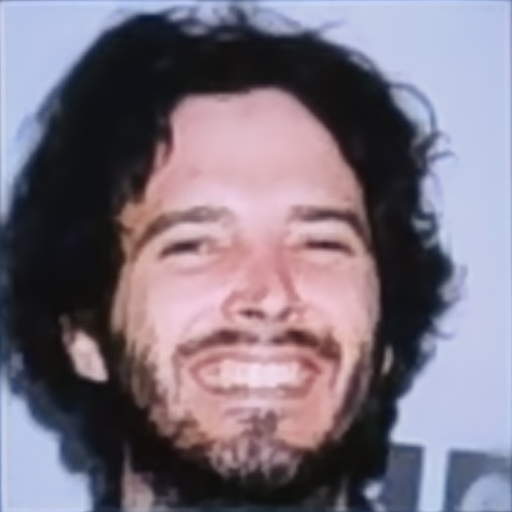} &
            \includegraphics[width=0.24\linewidth]{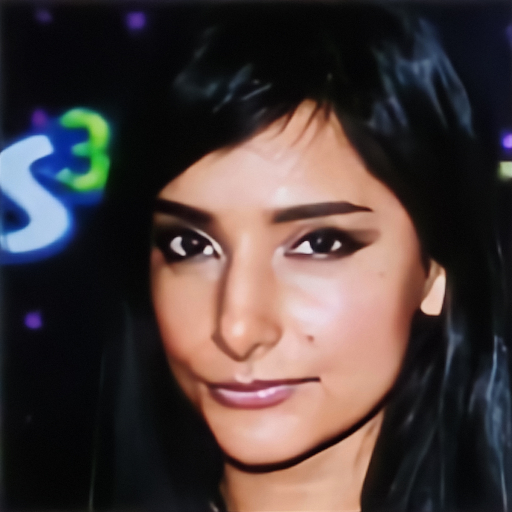} \\[-1pt]
            \multicolumn{2}{c}{AfarFace} \\[0.5pt]
            \includegraphics[width=0.24\linewidth]{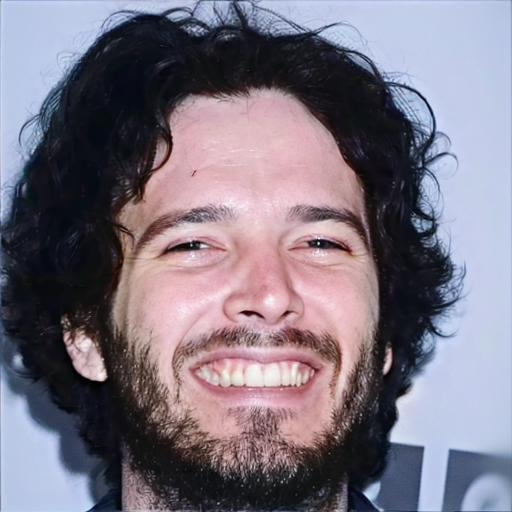} &
            \includegraphics[width=0.24\linewidth]{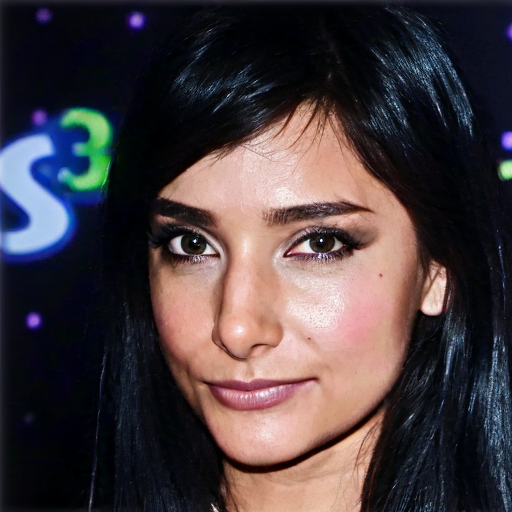} \\[-1pt]
            \multicolumn{2}{c}{CloserFace}
        \end{tabular}
    \end{tabular}};
        \draw[overlay, line width=\arrayrulewidth, dash pattern=on 2pt off 2pt]
            ([yshift=-1pt]panel.north) -- ([yshift=7pt]panel.south);
    \end{tikzpicture}} \vspace{-4mm}
    \caption{Restoration of real-world and AfarFace images. Top and bottom rows show degraded inputs and CloserFace results.} \vspace{-7mm}
    \label{fig:real-world-examples}
\end{figure}

Smartphone photography, particularly distant portrait capture with digital zoom, provides a representative setting for these issues. Such photography is common at concerts, sporting events, and graduation ceremonies. Public photographs of the subjects or images from personal albums may serve as references for subsequent restoration. However, capturing HQ images at a distance remains challenging. Digital zoom enlarges limited image information, while size constraints, limited light collection, and handheld shooting conditions affect image quality~\cite{han2023zoom,levoy2025indigo,dxomark2025honormagic7pro,dxomark2026xiaomi17promax}. The imaging pipeline therefore relies on denoising, reconstruction, and enhancement under computational and latency constraints. These constraints can leave distant faces clean and recognizable, yet lacking natural detail (Fig.~\ref{fig:real-world-examples}).

These processed inputs reflect the combined effects of image degradation and restoration. Training data should therefore account for both stages. Synthesis pipelines such as Real-ESRGAN~\cite{wang2021realesr} repeatedly combine blur, resizing, noise, and compression to simulate complex degradations. However, they do not explicitly include restoration processing, which is common in practical imaging pipelines. Partial restoration of heavily degraded images may leave residual degradations while introducing new processing artifacts. Such effects cannot be adequately simulated by simply reducing the severity of conventional degradations. Models trained with these pipelines may therefore fail to fully address texture smearing and other processing artifacts in real images. This motivates reducing the gap between synthetic training data and processed real-world inputs.

Beyond degradation modeling, facial structure and appearance priors play an important role in restoration. DAEFR~\cite{tsai2024daefr} learns domain-specific discrete representations to bridge the gap between LQ and HQ faces. Pretrained diffusion models~\cite{sd21,Rombach2022LDM,podell2023sdxl} offer rich generative priors for recovering natural details, while their conditioning mechanisms allow image information to guide restoration. OSDFace~\cite{wang2024osdface} encodes the LQ input into visual prompts based on a vector quantization dictionary. When input details are insufficient, photographs of the same person can provide complementary appearance cues. ReF-LDM~\cite{hsiao2024refldm} incorporates references through CacheKV, which caches reference key and value features for reuse. These methods demonstrate the value of image-based guidance. Fine-grained texture recovery requires guidance that retains local detail while maintaining overall structural consistency.

\begin{figure}[t]
    \centering
    \setlength{\tabcolsep}{0pt}{\scriptsize
    \begin{tabular}{@{}c@{\hspace{1.5pt}}c@{\hspace{1.5pt}}c@{\hspace{1.5pt}}c@{}}
        \includegraphics[width=0.24\linewidth]{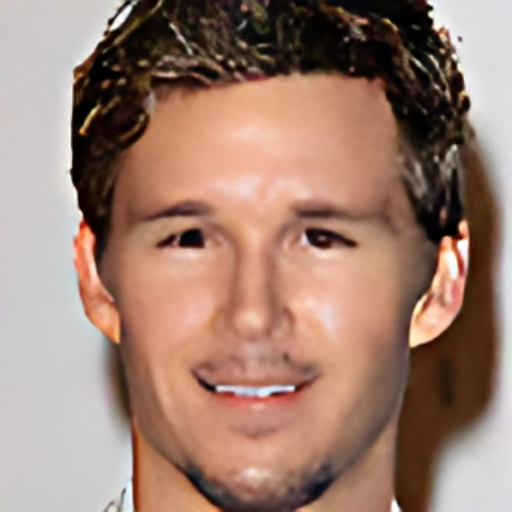} &
        \includegraphics[width=0.24\linewidth]{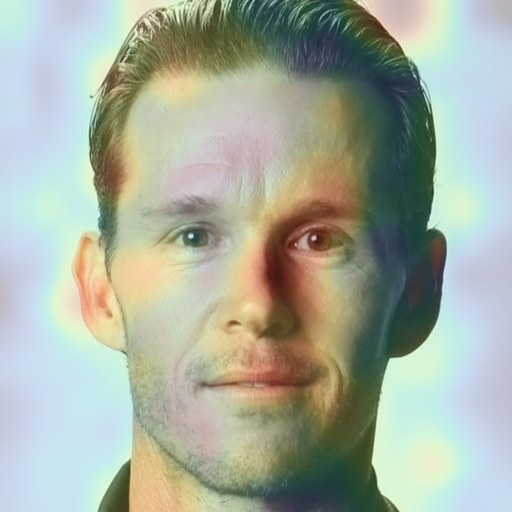} &
        \includegraphics[width=0.24\linewidth]{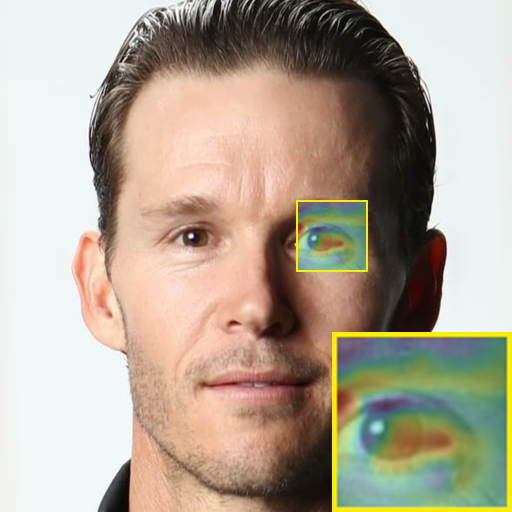} &
        \includegraphics[width=0.24\linewidth]{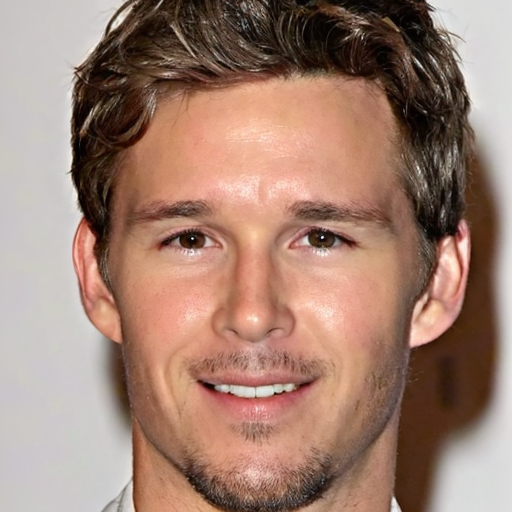} \\[0pt]
        \includegraphics[width=0.24\linewidth]{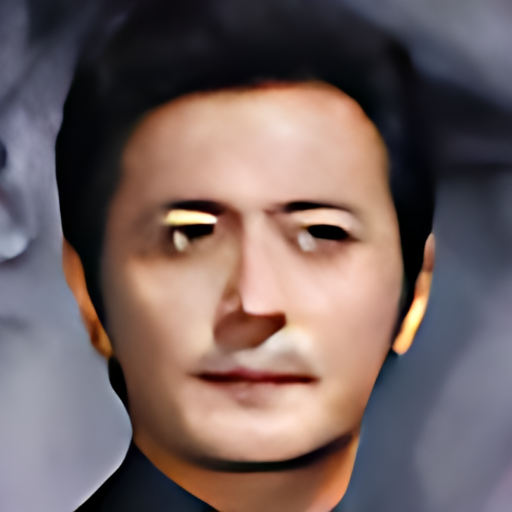} &
        \includegraphics[width=0.24\linewidth]{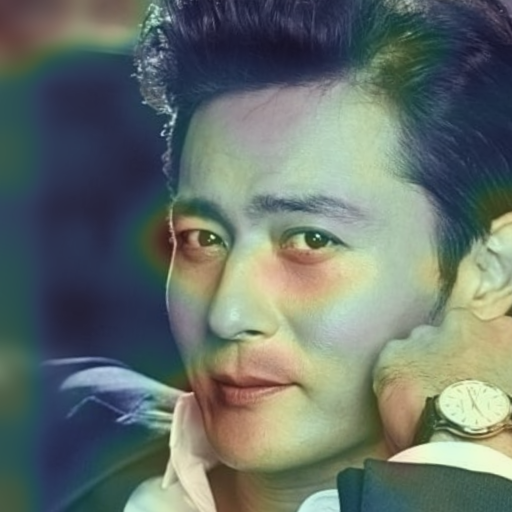} &
        \includegraphics[width=0.24\linewidth]{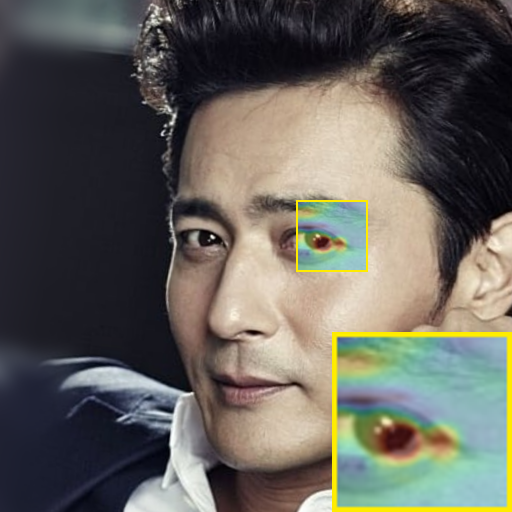} &
        \includegraphics[width=0.24\linewidth]{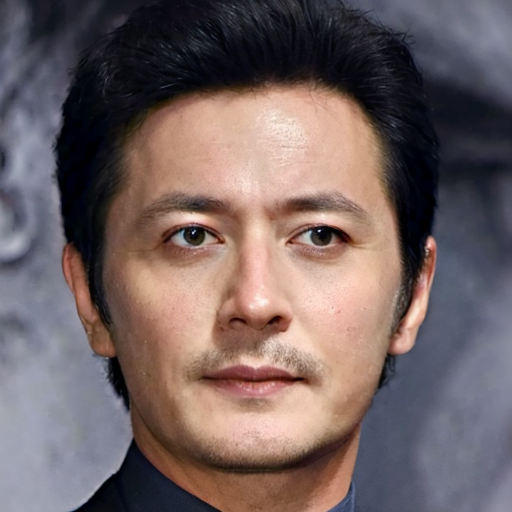} \\[-1pt]
        LQ & Global Attn. & Local Attn. & CloserFace
    \end{tabular}} \vspace{-3mm}
    \caption{Visualization of global and local reference prompt attention maps, alongside the LQ inputs and CloserFace results.}\vspace{-5mm}
    \label{fig:reference-attention}
\end{figure}

To address these challenges, we propose CloserFace, a one-step diffusion framework for real-world BFR under complex degradations, including texture smearing and restoration artifacts. \textbf{Firstly}, we propose restoration-augmented degradations to simulate residual degradations and processing artifacts, helping bridge the gap between synthetic training data and processed real-world inputs. \textbf{Secondly}, we propose dual-granularity visual guidance (DGVG), combining global and local visual prompts. As shown in Fig.~\ref{fig:reference-attention}, global prompts provide overall facial structure and appearance cues, while local prompts retain fine-grained patch features for texture reconstruction. We adopt additive reference conditioning, which augments the shared backbone via an independent branch. Lightweight routing supports restoration with or without references. \textbf{In addition}, we develop a controlled smartphone telephoto capture protocol and construct AfarFace for quantitative evaluation under practical imaging and processing conditions. Real LQ images provide supplementary qualitative validation.

Our contributions can be summarized as follows.
\begin{itemize}
    \item We propose restoration-augmented degradations simulating the effects of degradation and initial restoration. They cover texture smearing and restoration artifacts, bringing synthetic data closer to real-world LQ images.
    \item We propose CloserFace, a one-step diffusion framework for BFR with dual-granularity visual guidance (DGVG) for structure and texture. Its shared backbone supports restoration with or without additive references.
    \item We develop a controlled smartphone telephoto acquisition protocol and construct AfarFace, a paired test set for quantitative evaluation under practical imaging and on-device processing conditions.
    \item Experiments show that CloserFace achieves state-of-the-art quantitative performance and superior visual quality on existing benchmarks and AfarFace. Results on real-world degraded images demonstrate realistic detail recovery and effective artifact correction.
\end{itemize}

\section{Related work}
\label{sec:Related}

\subsection{Blind face restoration}

Blind face restoration aims to recover high-quality faces from low-quality images with unknown degradations. Since details may be lost in the input, many methods~\cite{zhou2022codeformer,wang2021gfpgan,li2020dfdnet,gu2022vqfr,wang2022restoreformer} use facial priors to guide restoration. VQFR~\cite{gu2022vqfr} combines facial detail priors from a vector-quantized codebook with input features using a parallel decoder. DAEFR~\cite{tsai2024daefr} uses association training to narrow the feature gap between high- and low-quality branches, then predicts indices in a high-quality codebook from their fused features to reconstruct facial images.

Some methods use reference images of the same person to provide identity information. ASFFNet~\cite{li2020asffnet} selects one of multiple references, aligns it to the input, and progressively incorporates its features through adaptive spatial feature fusion. DMDNet~\cite{li2022dmdnet} uses two memory dictionaries to store generic facial priors and identity-specific features. These methods show that both facial priors and reference images can provide cues for restoration.

\subsection{Diffusion-based face restoration}

Diffusion models provide rich generative priors for recovering realistic image details~\cite{li2025d3sr,2024s3diff,gong2025haodiff,gong2025osdhuman,wang2026strsr}. OSEDiff~\cite{wu2024osediff} achieves one-step real-world image super-resolution, with latent-space variational score distillation regularizing training; the authors also release a face restoration variant. For one-step face restoration, OSDFace~\cite{wang2024osdface} uses a visual representation embedder to convert the LQ input into prompts based on a vector quantization dictionary.

References can provide identity information for diffusion models. FaceMe~\cite{liu2025faceme} uses reference identity features as restoration prompts. ReF-LDM~\cite{hsiao2024refldm} incorporates references into latent diffusion via CacheKV. InstantRestore~\cite{zhang2025instantrestore} combines one-step diffusion with an attention-sharing mechanism for personalized face restoration. HonestFace~\cite{wang2026honestface} uses one-step diffusion, extracting identity information from the LQ input and multiple references, and applies masked face alignment for detail recovery.

\section{Method}
\begin{figure*}[t]
    \centering
    \includegraphics[width=\textwidth]{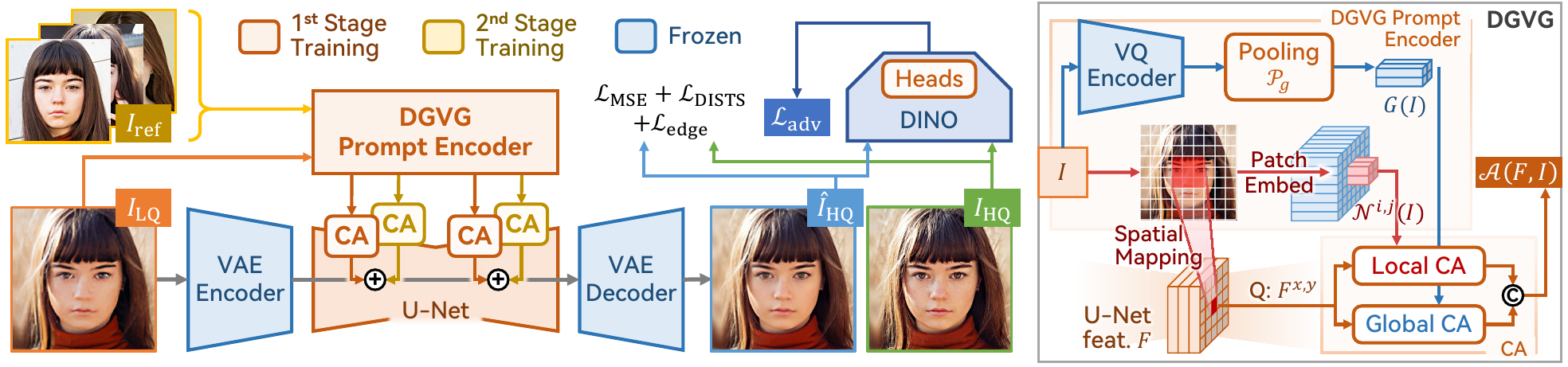} \vspace{-4mm}
    \caption{Overview of CloserFace. In Stage~1, the U-Net is fine-tuned via low-rank adaptation (LoRA) and the DGVG modules are trained for reference-free restoration, with VAE and VQ encoders frozen. In Stage~2, an independent reference attention branch is trained with the first-stage model frozen. Lightweight routing supports restoration with or without references. DGVG uses pooled VQ features and corresponding patch neighborhoods as global and local prompts to guide structure and texture reconstruction through cross-attention.}\vspace{-4mm}
    \label{fig:framework}
\end{figure*}

\vspace{-2mm}
Blind face restoration (BFR) requires accounting for both image degradation and subsequent processing, while using visual information to recover facial structure and details. In this section, we propose CloserFace, a one-step diffusion framework with dual-granularity visual guidance (DGVG), as illustrated in Fig.~\ref{fig:framework}. We first analyze how texture smearing arises and design restoration-augmented degradations to model texture smearing and restoration artifacts (Sec.~\ref{sec:degradation}). We describe the construction of global and local visual prompts and their interaction with the restoration backbone. Additive reference conditioning and lightweight branch routing enable a shared backbone to restore faces with or without references (Sec.~\ref{sec:visual_guidance}). Finally, we introduce the controlled smartphone telephoto acquisition protocol and the paired test set, AfarFace (Sec.~\ref{sec:data_acquisition}).

\vspace{-1mm}
\subsection{Degradation analysis and synthesis}
\vspace{-0.5mm}
\label{sec:degradation}
We focus on texture smearing and restoration artifacts in partially restored images. These effects arise from the combined influence of the original degradation and subsequent restoration processing. Degradation first damages fine image structures. Initial restoration reduces visible degradations through denoising and reconstruction. However, it does not fully recover missing textures and further suppresses local variations. The resulting images can retain clear contours but exhibit overly smooth interiors. Furthermore, when the images processed by the initial restoration model deviate from its training degradation distribution, the outputs may contain periodic spots or repetitive textures. These effects reduce the realism of local details even when the overall facial layout remains intact.

\begin{figure}[t]
    \centering
    \begin{subfigure}[t]{\linewidth}
        \centering
        \includegraphics[width=\linewidth]{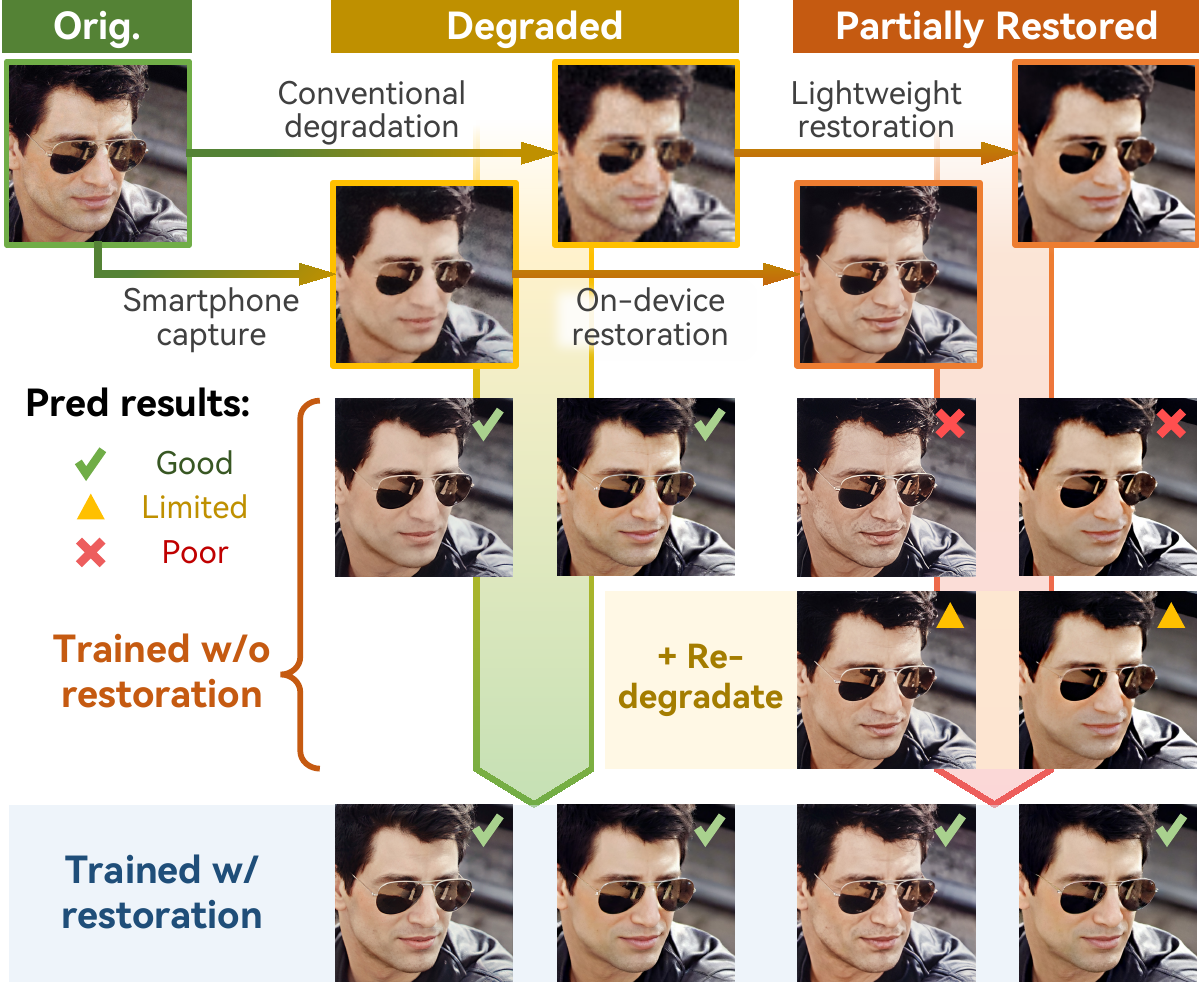}
        \caption{Training strategies and corresponding restoration results.}
        \label{fig:restoration_gap}
    \end{subfigure}

    \begin{subfigure}[t]{0.90\linewidth}
        \centering
        \includegraphics[width=\linewidth]{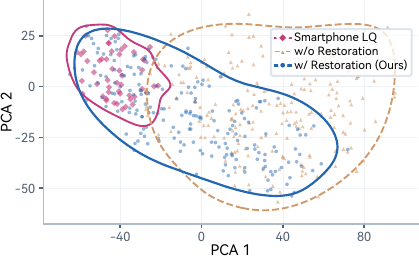}
        \caption{PCA of intermediate OSDFace U-Net features.}
        \label{fig:degradation_distribution}
    \end{subfigure} \vspace{-4mm}
\caption{Synthetic versus processed real-world inputs. (a) A model trained on conventional degradations leaves texture smearing when processing partially restored inputs. (b) Restoration-augmented samples extend toward the phone LQ distribution.}\vspace{-5mm}
    \label{fig:degradation_analysis}
\end{figure}

During smartphone telephoto capture, we observe that some devices initially display a visibly noisy image and then update it with a processed output. This processing reduces visible noise but may leave smeared textures or unrealistic local details. Fig.~\ref{fig:restoration_gap} illustrates this process and compares the subsequent restoration results. In this example, a model trained on conventional degradations effectively restores conventionally synthesized inputs. However, it leaves flat color patches and harsh details in captured and device-processed inputs. With re-degradation, results improve, but existing information is further damaged, leaving recovery incomplete. We refer to conventional degradations followed by lightweight restoration processing as \textbf{restoration-augmented degradations}. In contrast, a model trained on these degradations further improves local appearance. This comparison highlights the need for training data that cover processed images and their restoration requirements.

To analyze these differences, we extract intermediate U-Net~\cite{ronneberger2015unet} features from OSDFace~\cite{wang2024osdface} trained on conventional degradations and apply principal component analysis (PCA). As shown in Fig.~\ref{fig:degradation_distribution}, conventionally synthesized samples occupy a region shifted from smartphone LQ images in the first two principal components. Restoration-augmented degradations extend the synthetic distribution toward the smartphone LQ region, increasing its coverage. These results support incorporating restoration processing into data synthesis. The training inputs better cover the characteristics and restoration needs of real-world images.

Based on these observations, we construct restoration-augmented degradations. First, the initial degradation operator $\mathcal{D}_{\mathrm{front}}$ applies downsampling, noise, and blur to the source image $I_{\mathrm{HQ}}$ to simulate initial telephoto imaging conditions. Next, the lightweight restoration operator $\mathcal{R}$ processes the degraded input using Real-ESRGAN~\cite{wang2021realesr}, SCUNet~\cite{zhang2023scunet}, LIR~\cite{fan2024lir}, or SwinIR~\cite{liang2021swinir}, each selected with equal probability. Finally, with probability $30\%$, the post-degradation operator $\mathcal{D}_{\mathrm{post}}$ applies resizing, noise, JPEG compression, and similar operations to simulate secondary degradations during online transmission; otherwise, it is the identity mapping. The final training input is
\vspace{-1.5mm}
\begin{equation}
    I_{\mathrm{LQ}}
    = \mathcal{D}_{\mathrm{post}}\!\left(
    \mathcal{R}\!\left(
    \mathcal{D}_{\mathrm{front}}(I_{\mathrm{HQ}})
    \right)\right).
\end{equation}

\subsection{Dual-granularity guided restoration}
\label{sec:visual_guidance}
Realistic portrait restoration requires effective use of information from the LQ input $I_{\mathrm{LQ}}$ and optional reference images $I_{\mathrm{ref}}$. Following existing one-step diffusion restoration methods~\cite{wu2024osediff,gong2026lightup,li2025d3sr}, CloserFace first maps $I_{\mathrm{LQ}}$ into the latent space using the variational autoencoder (VAE)~\cite{kingma2014vae} encoder $\mathcal{E}$. At a fixed timestep $\tau$, the U-Net predicts noise to estimate the clean latent representation. A common approach uses an additional visual encoder to extract image features that guide the U-Net beyond the VAE latent representation~\cite{gong2025osdhuman,gong2025haodiff}. However, spatial compression and feature aggregation during encoding can discard fine-grained content, limiting the use of local texture information. We therefore propose dual-granularity visual guidance (DGVG), which combines global and local visual prompts to jointly guide the U-Net for structural fidelity and detail recovery. Finally, the VAE decoder $\mathcal{D}$ maps the estimated clean latent representation to the restored image $\hat{I}_{\mathrm{HQ}}$.

\textbf{For global guidance}, as shown in Fig.~\ref{fig:framework}, we use a frozen pretrained vector-quantized (VQ) encoder~\cite{oord2017vqvae} $\mathcal{E}_g$ to extract structural and appearance information from the conditioning image $I$. Continuous features before codebook lookup are retained to reduce information loss. For a $512\times512$ input, we flatten the $16\times16$ feature grid into spatial tokens and add low-frequency Fourier positional encodings $\gamma_g$. These encodings use normalized grid coordinates and frequencies $\{0.5,1,2\}$. An attention pooling module~\cite{lee2019attentionpool} $\mathcal{P}_g$ with 81 learnable queries produces global prompts as $G(I)=\mathcal{P}_g(\mathcal{E}_g(I)+\gamma_g)$.
\textbf{For local guidance}, we divide the full image into non-overlapping $8\times8$ pixel patches and linearly embed them into tokens $\mathcal{T}(I)=\{t^{x,y}\}_{x,y=1}^{64}$. We add the combined positional encoding $\gamma_l=\gamma_g+0.1\gamma_{\mathrm{high}}$, where $\gamma_{\mathrm{high}}$ uses frequencies $\{4,8,16\}$ and the shared $\gamma_g$ connects local and global guidance. Each target query $F^{x,y}$ accesses only the $9\times9$ neighborhood around its corresponding patch-grid location $(i,j)$, defined as $\mathcal{N}^{i,j}(I)=\{t^{x,y}\in\mathcal{T}(I):|x-i|\leq4,\ |y-j|\leq4\}$. Boundary windows shift inward to retain complete neighborhoods.

We divide the heads of each U-Net visual cross-attention layer into global and local groups at a $3{:}2$ ratio. Both form queries from U-Net features $F$ and add their positional encodings. The global group forms keys and values from $G(I)$, while the local group uses the corresponding neighborhood from $\mathcal{N}(I)=\{\mathcal{N}^{i,j}(I)\}_{i,j}$ for each query. Their attention outputs are computed independently, concatenated channel-wise, and injected back into the U-Net:
\begin{equation}
\vspace{-0.5mm}
    \mathcal{A}(F,I)
    = \operatorname{Attn}_g(F,G(I))
    \,\Vert\,
    \operatorname{Attn}_l(F,\mathcal{N}(I)).
\end{equation}

We adopt two-stage training to first learn restoration without references and then incorporate complementary reference information. \textbf{In the first stage}, we train the DGVG modules and fine-tune the U-Net backbone, while keeping the VAE and VQ encoders frozen. \textbf{In the second stage}, we freeze the first-stage model and train only the independent reference attention branch. This branch follows the same dual-granularity structure to extract overall appearance and local texture cues. For multiple references, we concatenate their global prompts for global attention and their corresponding neighborhood tokens for local attention. In particular, local attention accesses fine-grained skin, hair, and facial textures in HQ references, providing evidence for details missing from the LQ input. We denote the complete attention mappings, including output projections, by $\mathcal{A}_{\mathrm{LQ}}$ and $\mathcal{A}_{\mathrm{ref}}$. The feature update is given by:
\begin{equation}
\vspace{-0.5mm}
    F_{\mathrm{out}}
    =F+\mathcal{A}_{\mathrm{LQ}}(F,I_{\mathrm{LQ}})
    +r\,\mathcal{A}_{\mathrm{ref}}(F,I_{\mathrm{ref}}).
\end{equation}
The routing switch $r$ is 1 when references are provided and 0 otherwise. Both stages use the restoration objective computed between the prediction $\hat{I}_{\mathrm{HQ}}$ and the HQ image $I_{\mathrm{HQ}}$:
\begin{equation}
\vspace{-0.5mm}
    \mathcal{L}
    =\mathcal{L}_{\mathrm{MSE}}
    +\mathcal{L}_{\mathrm{DISTS}}
    +\mathcal{L}_{\mathrm{edge}}
    +0.001\mathcal{L}_{\mathrm{adv}},
\end{equation}
where $\mathcal{L}_{\mathrm{edge}}$ computes DISTS~\cite{ding2020dists} between the Sobel edge responses of the prediction and HQ. The adversarial loss $\mathcal{L}_{\mathrm{adv}}$ uses a multi-resolution discriminator with a frozen ConvNeXt backbone~\cite{liu2022convnext} pretrained with DINOv3~\cite{simeoni2026dinov3}. We jointly train the discriminator heads in the first stage and freeze the entire discriminator in the second stage.

\begin{figure*}[t]
    \centering
    \captionsetup[subfigure]{
        font=footnotesize,
        position=top,
        justification=raggedright,
        singlelinecheck=false,
        skip=1pt
    }

    \begin{subfigure}[b]{0.48\textwidth}
    \vspace{0pt}
    \centering
    \parbox[b]{\linewidth}{\centering\includegraphics[width=\linewidth]{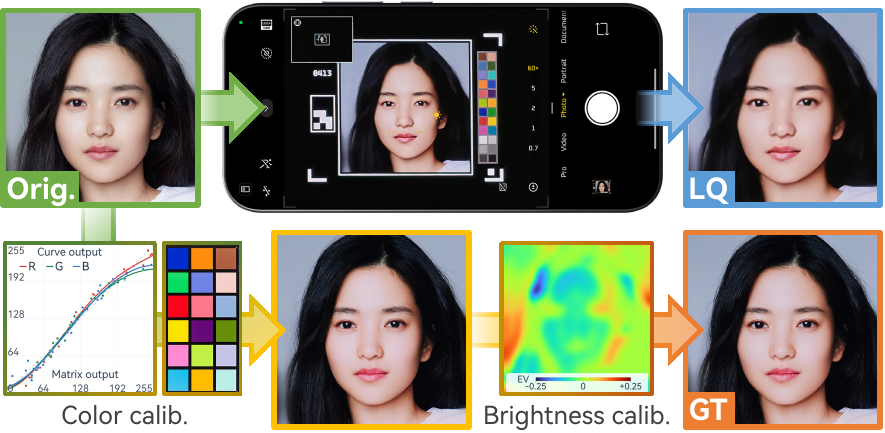}}
    \caption{Controlled capture and HQ calibration}
    \label{fig:color_pipeline}
\end{subfigure}\hfill
\begin{subfigure}[b]{0.506\textwidth}
    \vspace{0pt}
    \centering
    \parbox[b]{\linewidth}{\centering
    \setlength{\tabcolsep}{0.5pt}\footnotesize
        \begin{tabular}{cccc}
            \includegraphics[width=0.243\linewidth]{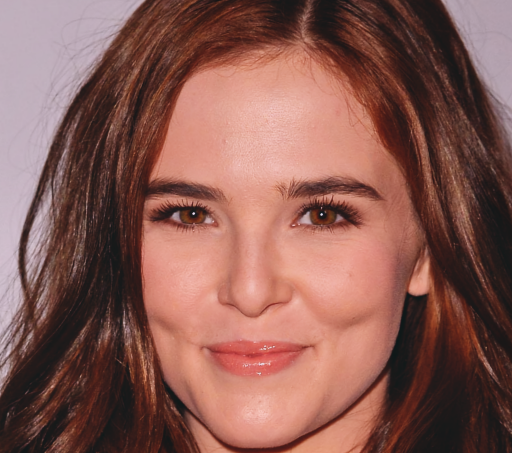} &
            \includegraphics[width=0.243\linewidth]{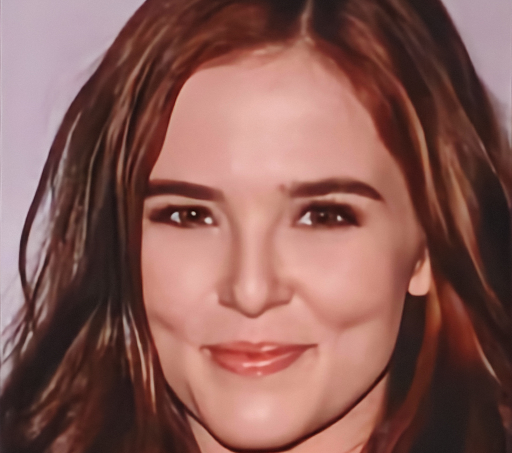} &
            \includegraphics[width=0.243\linewidth]{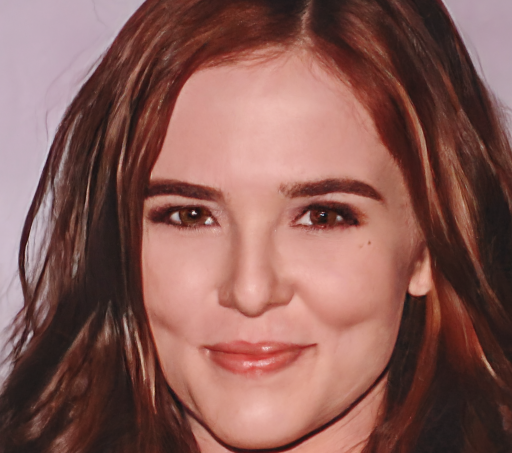} &
            \includegraphics[width=0.243\linewidth]{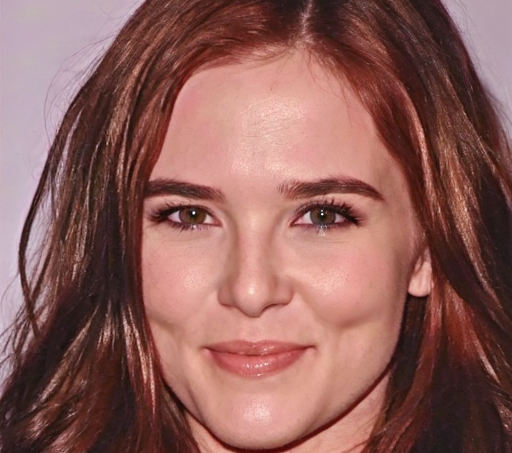} \\[-0.5mm]

            \includegraphics[width=0.243\linewidth]{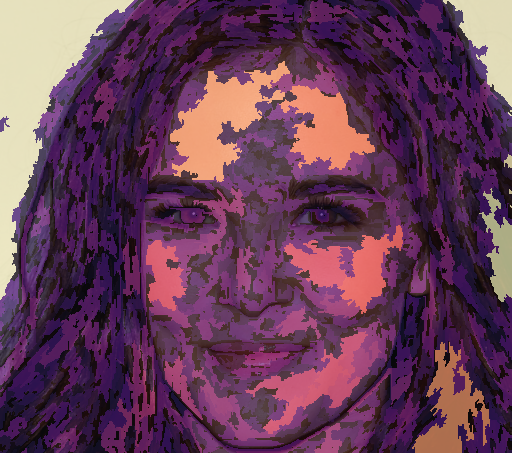} &
            \includegraphics[width=0.243\linewidth]{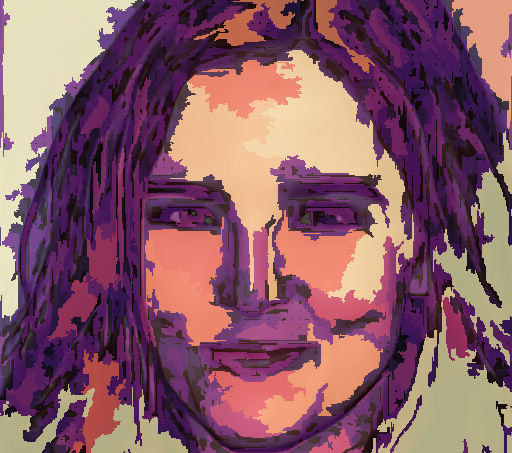} &
            \includegraphics[width=0.243\linewidth]{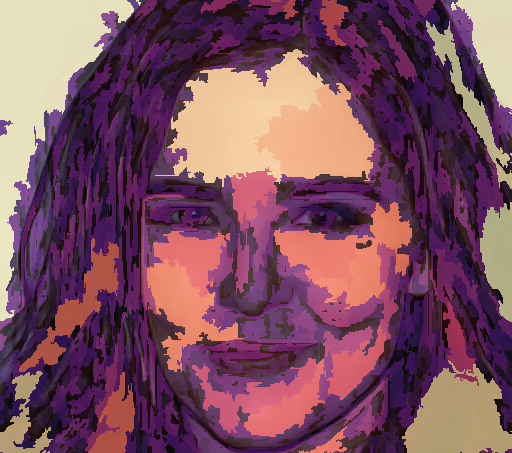} &
            \includegraphics[width=0.243\linewidth]{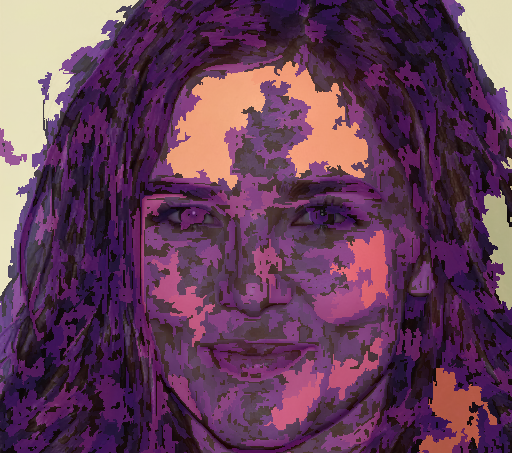} \\[-0.75mm]
             HQ & LQ & PMRF & CloserFace
        \end{tabular}\vspace{-1.5mm}}
        \caption{Region-based analysis of texture smearing}
        \label{fig:oversmoothing}
    \end{subfigure} \vspace{-3mm}
\caption{Paired acquisition and texture smearing analysis. (a) We capture displayed portraits using smartphone digital zoom and calibrate the source image's color and local brightness to obtain paired HQ. (b) HQ, LQ, and restorations with merged-region area maps; brighter colors indicate larger regions. Smearing enlarges merged LQ regions and persists with PMRF; CloserFace recovers finer local variations.}\vspace{-4mm}
    \label{fig:color_and_oversmoothing}
\end{figure*}

\subsection{AfarFace acquisition and calibration}
\label{sec:data_acquisition}
To evaluate restoration under real imaging and on-device processing conditions, we develop a controlled smartphone telephoto acquisition protocol and construct AfarFace, a paired face restoration test set. We display each portrait on a high-resolution screen alongside alignment markers, an image identifier, and a color calibration chart, as shown in Fig.~\ref{fig:color_pipeline}. We then capture it using telephoto and high-magnification digital zoom settings on multiple smartphones. This protocol preserves the devices' imaging and restoration processing while linking the HQ source to the captured LQ image. After acquisition, we use the image identifiers to match captured samples with their sources. We estimate a geometric transform from the alignment markers and map the portrait region onto a common $512\times512$ grid.

Smartphone imaging and on-device processing alter image color and brightness, creating color differences between the source image and the captured LQ image. To preserve differences across device processing pipelines and reduce their impact on paired evaluation, we keep the LQ image unchanged and adjust its corresponding HQ target. We combine color-chart observations with low-frequency color information from the geometrically aligned portrait pair. We first fit an affine transform in sRGB space using a color matrix $M$ and a bias $b$. We then fix this transform and fit smooth, monotonic fifth-degree curves $\mathcal{C}$ for individual channels. The color mapping at pixel location $p$ is
\begin{equation}
\vspace{-0.5mm}
    I_{\mathrm{HQ}}^{\mathrm{color}}(p)
    =\mathcal{C}\left(\operatorname{clip}\left(M I_{\mathrm{HQ}}^{\mathrm{orig}}(p)+b\right)\right).
\end{equation}
Both fitting stages use the mean squared errors of the chart and portrait samples, denoted by $\mathcal{E}_{\mathrm{chart}}$ and $\mathcal{E}_{\mathrm{portrait}}$, with equal weights. The portrait term compares smoothed colors to reduce the influence of detail degradation. During curve fitting, we apply the curves before Gaussian smoothing. A regularization term $\mathcal{R}_{\mathrm{color}}$ encourages curve smoothness and weakly penalizes deviations from the identity mapping. The resulting fitting objective is defined as follows:
\begin{equation}
    \mathcal{L}_{\mathrm{color}}=
    \tfrac{1}{2}\mathcal{E}_{\mathrm{chart}}+\tfrac{1}{2}\mathcal{E}_{\mathrm{portrait}}+\mathcal{R}_{\mathrm{color}}.
\end{equation}

In practice, on-device processing such as high dynamic range (HDR) imaging and multi-frame fusion also adjusts local brightness~\cite{Hasinoff2016HDR,zhang2025bracketire}. These variations are hard to match by a global color mapping. We therefore estimate a smooth exposure field $g(p)$ in linear RGB space using the low-frequency luminance of the corresponding portrait pair. We constrain exposure adjustments to $\pm0.25$ exposure value (EV) and limit highlight gains to avoid abrupt brightness changes and gradients. Let $\Gamma^{-1}$ denote the conversion from sRGB to linear RGB, and $\Gamma$ its inverse. The calibrated HQ target is then given by:
\begin{equation}
    I_{\mathrm{HQ}}^{\mathrm{cal}}(p)
    =
    \Gamma\left(
    g(p)\,
    \Gamma^{-1}\left(I_{\mathrm{HQ}}^{\mathrm{color}}(p)\right)
    \right).
\end{equation}
To support consistent paired evaluation, this process reduces color and low-frequency brightness differences between the captured LQ and the calibrated HQ while retaining sharp structures and fine details from the source image.

With paired real captures, we further analyze the appearance of texture smearing. Device-processed images lose fine texture variations and exhibit large regions of nearly uniform color or gradual changes. Similar patterns remain in some restored outputs. These regions have nearly constant gradients, which motivates an analysis of gradient variations. We construct a six-dimensional field from RGB gradients. Using a regular $64\times64$ grid as markers, we apply watershed segmentation to the magnitude map of the gradient. We then merge adjacent regions based on their combined gradient dispersion. The merging threshold is the 15th percentile of initial adjacent-region merging costs in each HQ and is shared across its corresponding LQ and restoration outputs. As shown in Fig.~\ref{fig:oversmoothing}, the large smeared regions in the LQ images correspond to merged regions and fewer partitions. Therefore, we quantify partition loss within a shared HQ-derived facial skin mask using the region-count deficit (RCD), defined as $C(I)=\max(0,1-N_I/N_{\mathrm{HQ}})$. Here, $N_I$ and $N_{\mathrm{HQ}}$ denote the corresponding region counts of the evaluated image and HQ, respectively. This deficit characterizes partition loss associated with texture smearing within the mask.

\begin{table*}[t]
\setlength{\arrayrulewidth}{0.5pt}
\setlength{\tabcolsep}{3pt}
\newcommand{\padabove}{\rule[-\dimexpr\dp\strutbox+0.8pt\relax]{0pt}{0pt}}
\newcommand{\padbelow}{\rule{0pt}{\dimexpr\ht\strutbox+1.8pt\relax}}
\small
\centering
\caption{Quantitative comparison on ReFace-Test and CelebA-Test-Ref. Ref. indicates whether reference images are used during inference. Deg. denotes the ArcFace angular distance in degrees. C-IQA and M-IQA denote CLIP-IQA+ and MANIQA, respectively. The best and second-best results for each dataset and metric are highlighted in \textcolor{red}{red} and \textcolor{blue}{blue}, respectively.}
\label{tab:main_comparison}
\vspace{-3mm}
\begin{tabular}{l|c|l|cccc|cc|cccc}
\toprule[0.15em]
\rowcolor{color2}
Dataset & Ref. & Method & PSNR$\uparrow$ & SSIM$\uparrow$ & DISTS$\downarrow$ & LPIPS$\downarrow$ & Deg.$\downarrow$ & LMD$\downarrow$ & C-IQA$\uparrow$ & TOPIQ$\uparrow$ & M-IQA$\uparrow$ & MUSIQ$\uparrow$ \\
\midrule[0.15em]
\multirow{12}{*}{\shortstack{ReFace-\\Test}} & $\times$ & VQFR~\cite{gu2022vqfr} & 23.60 & 0.6858 & 0.1668 & 0.2438 & 39.0716 & 2.7266 & 0.7800 & 0.8378 & 0.4994 & 71.5481 \\
& $\times$ & DAEFR~\cite{tsai2024daefr} & 22.15 & 0.6507 & 0.1644 & 0.2360 & 46.5250 & 3.0631 & \textcolor{red}{0.7879} & \textcolor{blue}{0.8502} & 0.5183 & 73.4727 \\
 & $\times$ & PMRF~\cite{ohayon2025pmrf} & 24.49 & 0.7051 & 0.1741 & 0.2559 & 38.5226 & 2.7405 & 0.6671 & 0.6972 & 0.4007 & 63.6470 \\
 & $\times$ & OSDFace~\cite{wang2024osdface} & 22.39 & 0.6638 & 0.1739 & 0.2446 & 37.3440 & 2.5378 & 0.7747 & 0.8168 & \textcolor{blue}{0.5485} & 73.2727 \padabove \\
\cline{2-13}
 \padbelow& $\checkmark$ & ASFFNet~\cite{li2020asffnet} & 23.98 & \textcolor{blue}{0.7099} & 0.1621 & 0.2371 & 40.1598 & 3.6454 & 0.7082 & 0.7515 & 0.4201 & 65.8714 \\
 & $\checkmark$ & DMDNet~\cite{li2022dmdnet} & 23.58 & 0.7006 & 0.1839 & 0.2645 & 39.4908 & 3.3340 & 0.7141 & 0.7327 & 0.4553 & 67.3764 \\
 & $\checkmark$ & ReF-LDM~\cite{hsiao2024refldm} & 24.49 & \textcolor{red}{0.7135} & 0.1676 & 0.2414 & 35.8434 & 2.5159 & 0.7289 & 0.7819 & 0.4670 & 66.1095 \\
 & $\checkmark$ & FaceMe~\cite{liu2025faceme} & \textcolor{blue}{24.88} & \textcolor{red}{0.7135} & 0.1741 & 0.2418 & 36.6671 & 2.5165 & 0.7280 & 0.7709 & 0.4828 & 67.1394 \\
 & $\checkmark$ & InstantRestore~\cite{zhang2025instantrestore} & 24.13 & 0.6973 & 0.1515 & 0.2047 & 35.4843 & 2.6182 & 0.7490 & 0.8177 & 0.4213 & 70.0804 \\
 & $\checkmark$ & HonestFace~\cite{wang2026honestface} & 23.75 & 0.6991 & 0.1601 & 0.2242 & 36.3752 & 2.5281 & 0.7547 & 0.7493 & 0.5080 & 70.1471 \padabove \\
\cline{2-13}
\padbelow& $\times$ & CloserFace (ours) & 24.84 & 0.7027 & \textcolor{blue}{0.1337} & \textcolor{blue}{0.1904} & \textcolor{blue}{33.9345} & \textcolor{blue}{2.0820} & 0.7810 & \textcolor{red}{0.8590} & 0.5212 & \textcolor{red}{74.2400} \\
 & $\checkmark$ & CloserFace (ours) & \textcolor{red}{24.96} & 0.7094 & \textcolor{red}{0.1233} & \textcolor{red}{0.1808} & \textcolor{red}{33.4090} & \textcolor{red}{2.0366} & \textcolor{blue}{0.7839} & 0.8431 & \textcolor{red}{0.5488} & \textcolor{blue}{73.6596} \padabove \\
\hline
\padbelow\multirow{12}{*}{\shortstack{CelebA-\\Test-Ref}} & $\times$ & VQFR~\cite{gu2022vqfr} & 23.15 & 0.6640 & 0.1784 & 0.2823 & 39.4569 & 2.8720 & 0.7601 & 0.8266 & 0.5076 & 70.4523 \\
& $\times$ & DAEFR~\cite{tsai2024daefr} & 21.57 & 0.6186 & 0.1767 & 0.2738 & 46.8537 & 3.3907 & \textcolor{blue}{0.7688} & \textcolor{blue}{0.8438} & 0.5330 & 72.7021 \\
 & $\times$ & PMRF~\cite{ohayon2025pmrf} & 24.04 & 0.6827 & 0.1774 & 0.2802 & 38.7832 & 2.8221 & 0.6568 & 0.6889 & 0.4190 & 63.0922 \\
 & $\times$ & OSDFace~\cite{wang2024osdface} & 22.03 & 0.6393 & 0.1804 & 0.2754 & 37.6099 & 2.6604 & 0.7536 & 0.8058 & \textcolor{blue}{0.5569} & 72.3966 \padabove \\
\cline{2-13}
 \padbelow& $\checkmark$ & ASFFNet~\cite{li2020asffnet} & 23.51 & 0.6849 & 0.1711 & 0.2678 & 41.0073 & 3.6820 & 0.6925 & 0.7444 & 0.4347 & 65.6919 \\
 & $\checkmark$ & DMDNet~\cite{li2022dmdnet} & 23.27 & 0.6804 & 0.1914 & 0.2966 & 39.9995 & 3.4234 & 0.6883 & 0.7173 & 0.4633 & 65.9727 \\
 & $\checkmark$ & ReF-LDM~\cite{hsiao2024refldm} & 24.16 & \textcolor{red}{0.6952} & 0.1805 & 0.2787 & 36.6905 & 2.6942 & 0.7017 & 0.7601 & 0.4728 & 64.4700 \\
 & $\checkmark$ & FaceMe~\cite{liu2025faceme} & 24.36 & \textcolor{blue}{0.6926} & 0.1849 & 0.2755 & 36.9785 & 2.6428 & 0.7015 & 0.7519 & 0.5008 & 65.3778 \\
 & $\checkmark$ & InstantRestore~\cite{zhang2025instantrestore} & 23.63 & 0.6674 & 0.1701 & 0.2401 & 35.9508 & 2.7234 & 0.7270 & 0.8058 & 0.4315 & 69.0608 \\
 & $\checkmark$ & HonestFace~\cite{wang2026honestface} & 23.35 & 0.6776 & 0.1674 & 0.2551 & 36.6275 & 2.6280 & 0.7386 & 0.7394 & 0.5256 & 69.1385 \padabove \\
\cline{2-13}
\padbelow& $\times$ & CloserFace (ours) & \textcolor{blue}{24.48} & 0.6830 & \textcolor{blue}{0.1429} & \textcolor{blue}{0.2173} & \textcolor{blue}{33.8404} & \textcolor{blue}{2.1431} & 0.7655 & \textcolor{red}{0.8507} & 0.5452 & \textcolor{red}{73.3860} \\
 & $\checkmark$ & CloserFace (ours) & \textcolor{red}{24.55} & 0.6881 & \textcolor{red}{0.1361} & \textcolor{red}{0.2127} & \textcolor{red}{33.5774} & \textcolor{red}{2.1161} & \textcolor{red}{0.7707} & 0.8378 & \textcolor{red}{0.5719} & \textcolor{blue}{72.8103} \\
\specialrule{0.15em}{0pt}{0pt}
\end{tabular}\vspace{-3mm}
\end{table*}

\section{Experiments}
\vspace{-1mm}
\subsection{Experimental settings}
\paragraph{Training datasets.}
We use HQ images from FFHQ~\cite{karras2019ffhq} for reference-free training and synthesize LQ inputs using the restoration-augmented degradation pipeline described in Sec.~\ref{sec:degradation}. Detailed settings are provided in the supplementary material. For reference-conditioned training, we use the training splits of FFHQ-Ref~\cite{hsiao2024refldm} and ReFace-HQ~\cite{tao2025mgfr}, with other images of the same person serving as references. All training images are processed at $512\times512$ resolution.

\vspace{-4mm}
\paragraph{Test datasets.}
We evaluate on ReFace-Test~\cite{tao2025mgfr} and CelebA-Test-Ref~\cite{hsiao2024refldm} using their official evaluation settings. We randomly select 200 source portraits from these datasets and capture each with five smartphones following Sec.~\ref{sec:data_acquisition}, yielding AfarFace with 1,000 paired test images. It covers real imaging degradations and on-device processing effects. We further assemble a real-world test set of 230 images from concert photographs and images captured with digital zoom from PIQ~\cite{chahine2023piq} for real-world evaluation.

\vspace{-4mm}
\paragraph{Evaluation metrics.}
We assess restoration fidelity using full-reference image quality assessment (IQA) metrics, PSNR, SSIM~\cite{wang2004ssim}, DISTS~\cite{ding2020dists}, and LPIPS~\cite{zhang2018lpips}. ArcFace~\cite{deng2019arcface} angular distance and landmark distance (LMD)~\cite{gu2022vqfr} measure identity and structure preservation, respectively. We evaluate perceptual quality using no-reference IQA metrics, including the face-specific TOPIQ~\cite{Chen2024topiq}, MANIQA trained on KADID~\cite{yang2022maniqa}, MUSIQ~\cite{ke2021musiq}, and CLIP-IQA+~\cite{wang2022clipiqa}. For AfarFace, we additionally report the region-count deficit (RCD) defined in Sec.~\ref{sec:data_acquisition} to assess partition loss associated with texture smearing within skin masks.

\vspace{-4mm}
\paragraph{Implementation details.}
We initialize CloserFace from Stable Diffusion 2.1~\cite{sd21} and adopt two-stage training. We use the pretrained VQ~\cite{oord2017vqvae} encoder from OSDFace~\cite{wang2024osdface}. In the first stage, we train the DGVG modules and fine-tune the U-Net~\cite{ronneberger2015unet} using LoRA~\cite{hu2022lora} with rank 32, while keeping the VAE and VQ encoder frozen. In the second stage, we freeze the first-stage model and optimize only the independent reference attention branch. Both stages use 2 NVIDIA A6000 GPUs with a total batch size of 2 and a learning rate of $10^{-5}$. We train for 120,000 and 50,000 iterations in the first and second training stages, respectively.

\vspace{-4mm}
\paragraph{Compared methods.}
We compare CloserFace with several representative methods. Reference-free methods include DAEFR~\cite{tsai2024daefr}, VQFR~\cite{gu2022vqfr}, OSDFace~\cite{wang2024osdface}, and PMRF~\cite{ohayon2025pmrf}. Reference-based methods include ASFFNet~\cite{li2020asffnet}, DMDNet~\cite{li2022dmdnet}, FaceMe~\cite{liu2025faceme}, ReF-LDM~\cite{hsiao2024refldm}, InstantRestore~\cite{zhang2025instantrestore}, and HonestFace~\cite{wang2026honestface}.

\begin{figure*}[t]
\setlength{\tabcolsep}{1pt}
\renewcommand{\arraystretch}{0.8}
\centering
\begin{tabular}{cccccccccc}
\includegraphics[width=\dimexpr(\linewidth-20\tabcolsep)/10\relax]{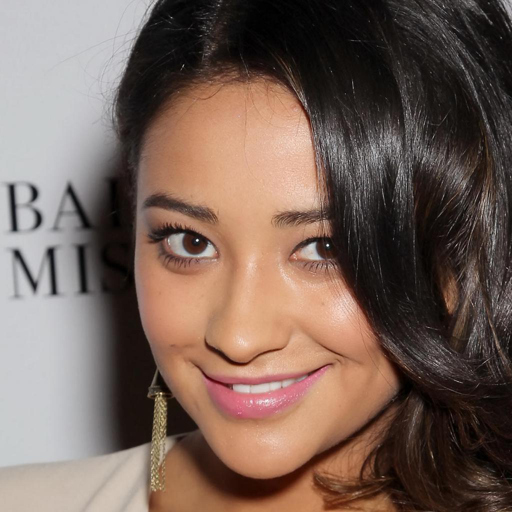} &
\includegraphics[width=\dimexpr(\linewidth-20\tabcolsep)/10\relax]{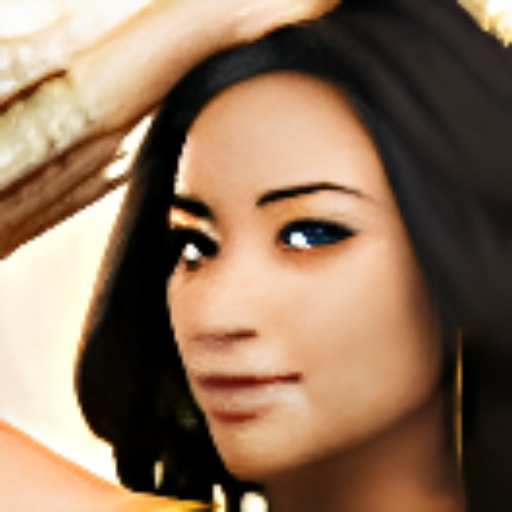} &
\includegraphics[width=\dimexpr(\linewidth-20\tabcolsep)/10\relax]{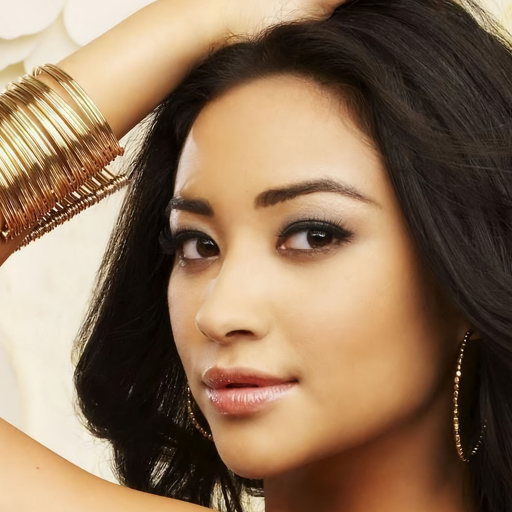} &
\includegraphics[width=\dimexpr(\linewidth-20\tabcolsep)/10\relax]{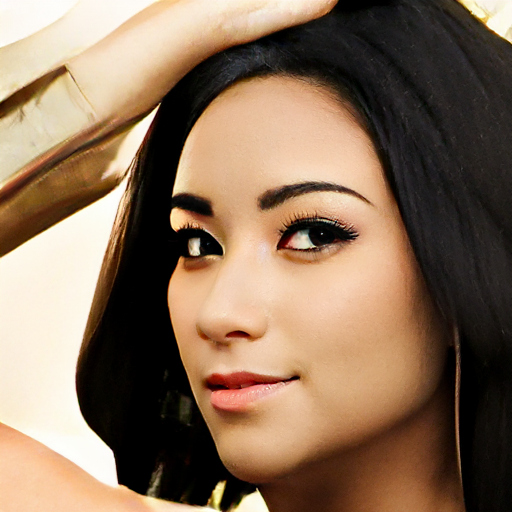} &
\includegraphics[width=\dimexpr(\linewidth-20\tabcolsep)/10\relax]{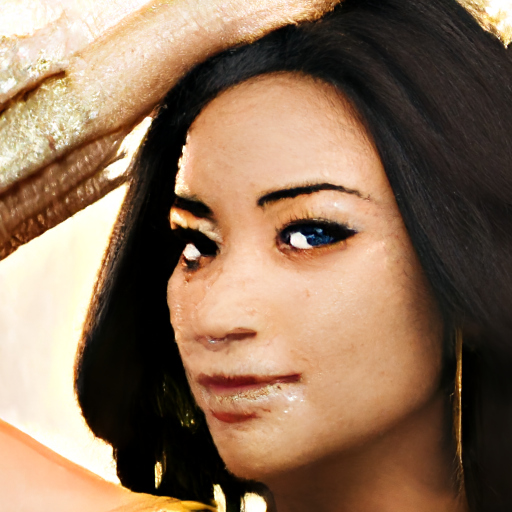} &
\includegraphics[width=\dimexpr(\linewidth-20\tabcolsep)/10\relax]{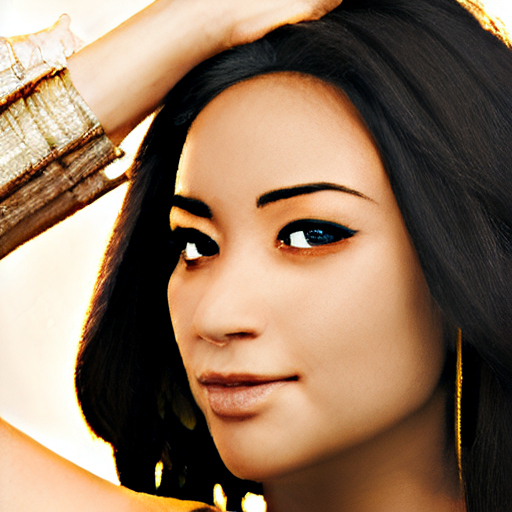} &
\includegraphics[width=\dimexpr(\linewidth-20\tabcolsep)/10\relax]{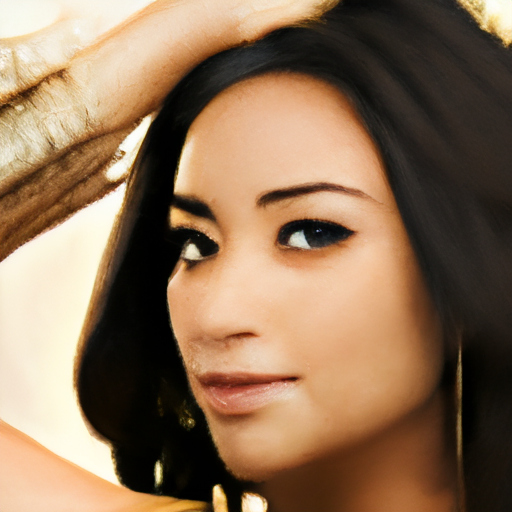} &
\includegraphics[width=\dimexpr(\linewidth-20\tabcolsep)/10\relax]{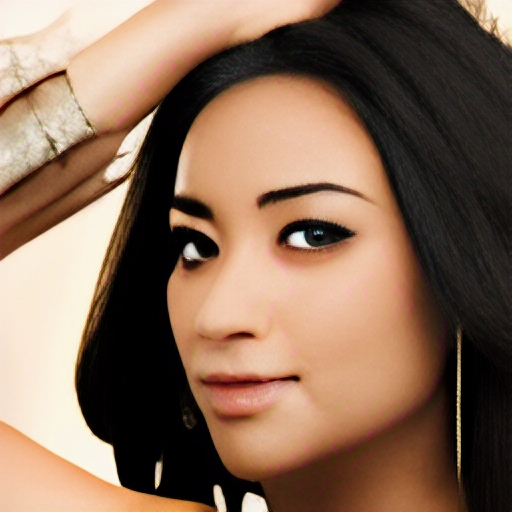} &
\includegraphics[width=\dimexpr(\linewidth-20\tabcolsep)/10\relax]{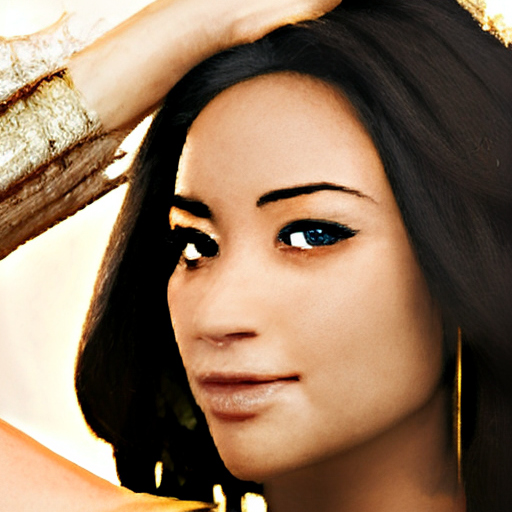} &
\includegraphics[width=\dimexpr(\linewidth-20\tabcolsep)/10\relax]{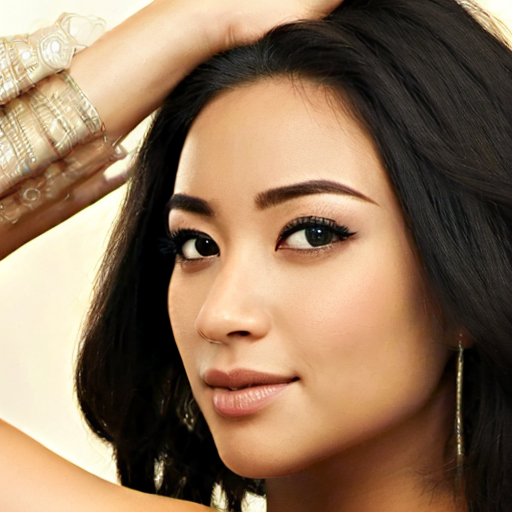} \\[0pt]
\includegraphics[width=\dimexpr(\linewidth-20\tabcolsep)/10\relax]{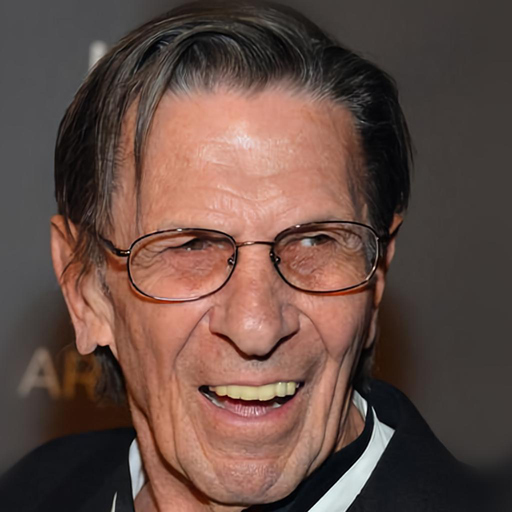} &
\includegraphics[width=\dimexpr(\linewidth-20\tabcolsep)/10\relax]{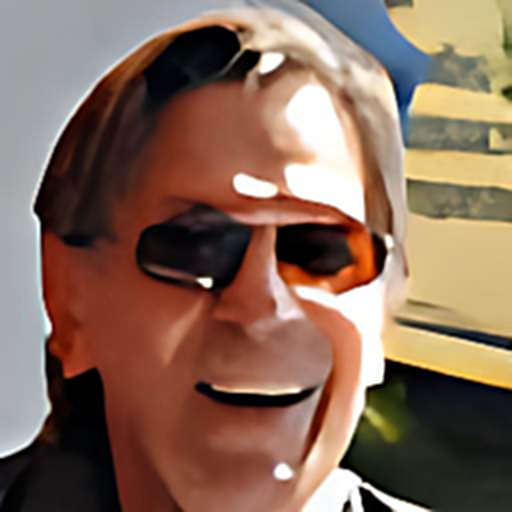} &
\includegraphics[width=\dimexpr(\linewidth-20\tabcolsep)/10\relax]{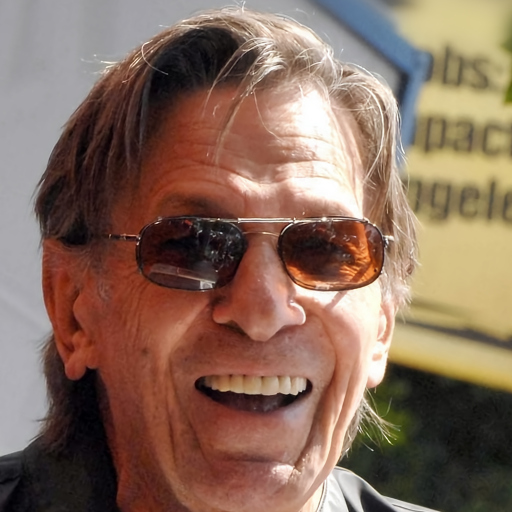} &
\includegraphics[width=\dimexpr(\linewidth-20\tabcolsep)/10\relax]{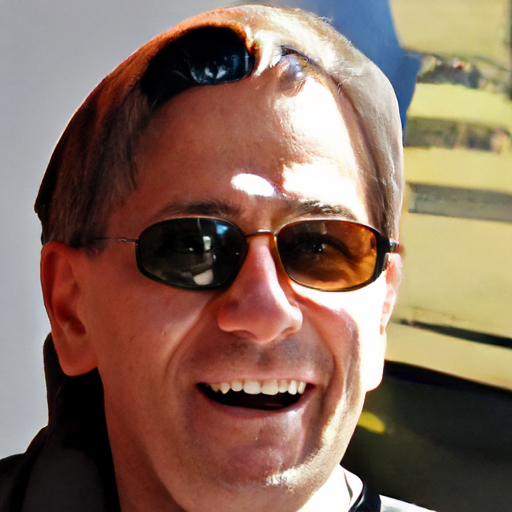} &
\includegraphics[width=\dimexpr(\linewidth-20\tabcolsep)/10\relax]{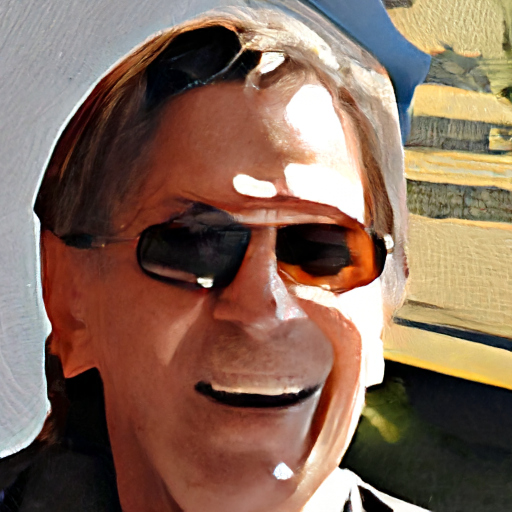} &
\includegraphics[width=\dimexpr(\linewidth-20\tabcolsep)/10\relax]{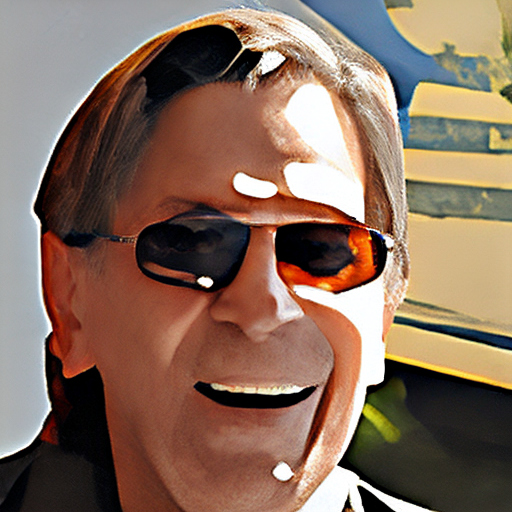} &
\includegraphics[width=\dimexpr(\linewidth-20\tabcolsep)/10\relax]{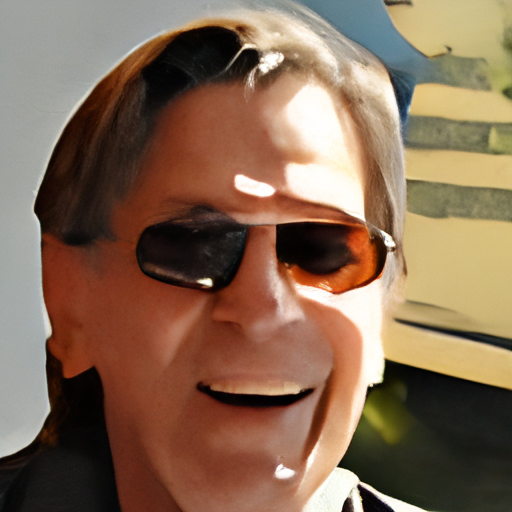} &
\includegraphics[width=\dimexpr(\linewidth-20\tabcolsep)/10\relax]{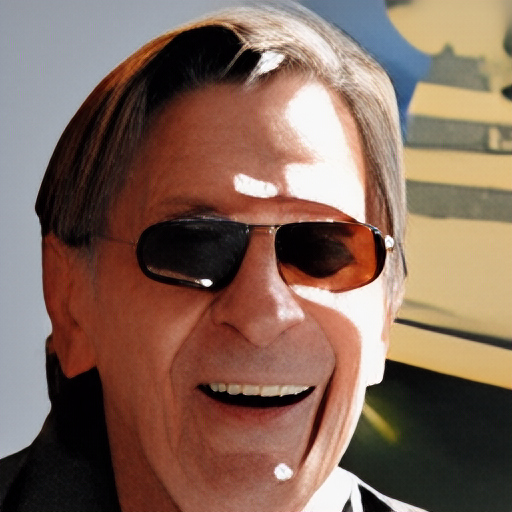} &
\includegraphics[width=\dimexpr(\linewidth-20\tabcolsep)/10\relax]{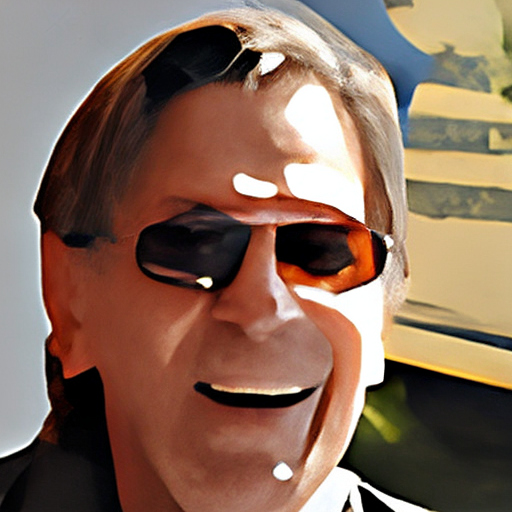} &
\includegraphics[width=\dimexpr(\linewidth-20\tabcolsep)/10\relax]{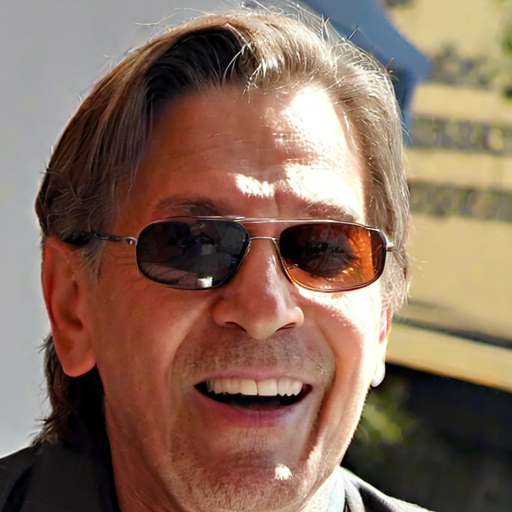} \\[-3pt]
\scriptsize Ref~(\text{CelebA}) & \scriptsize LQ & \scriptsize HQ & \scriptsize DAEFR & \scriptsize PMRF & \scriptsize OSDFace & \scriptsize ReF-LDM & \scriptsize InstantRestore & \scriptsize HonestFace & \scriptsize CloserFace \\[0.5pt]
\includegraphics[width=\dimexpr(\linewidth-20\tabcolsep)/10\relax]{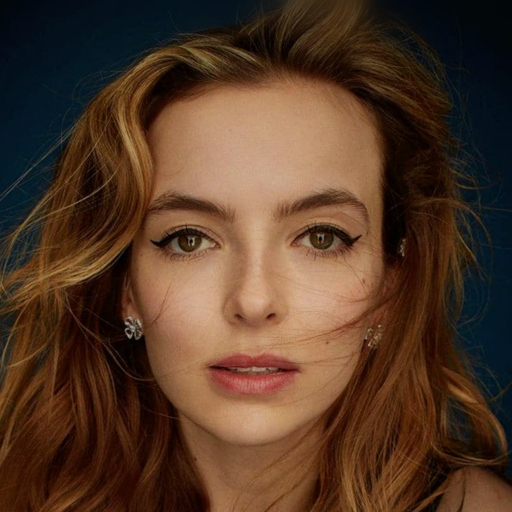} &
\includegraphics[width=\dimexpr(\linewidth-20\tabcolsep)/10\relax]{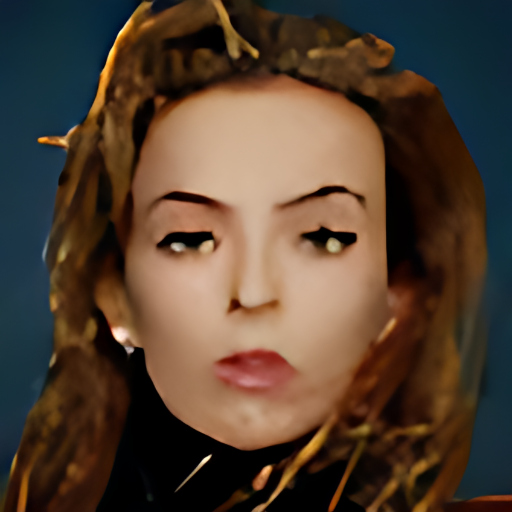} &
\includegraphics[width=\dimexpr(\linewidth-20\tabcolsep)/10\relax]{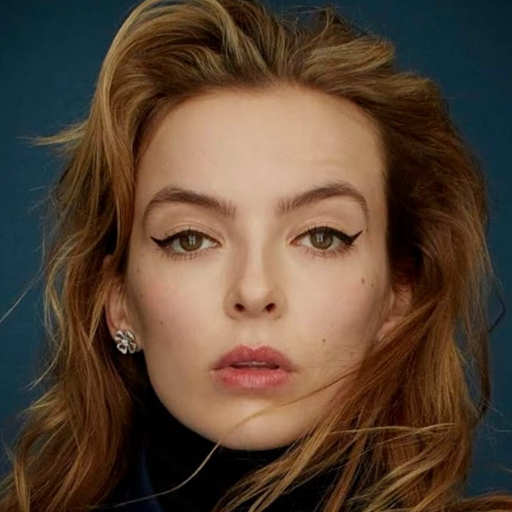} &
\includegraphics[width=\dimexpr(\linewidth-20\tabcolsep)/10\relax]{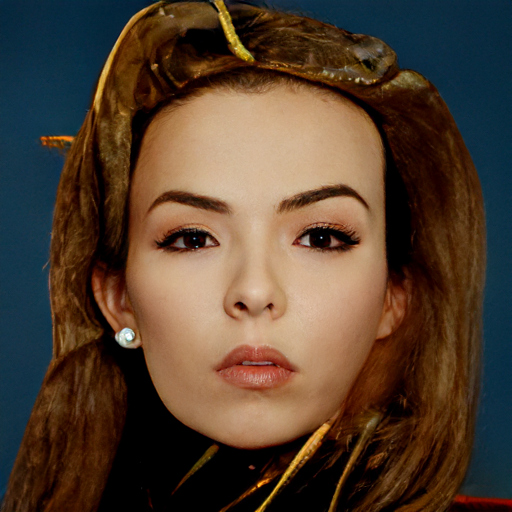} &
\includegraphics[width=\dimexpr(\linewidth-20\tabcolsep)/10\relax]{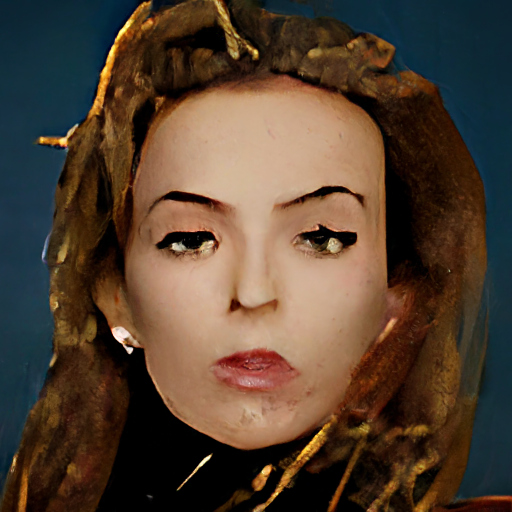} &
\includegraphics[width=\dimexpr(\linewidth-20\tabcolsep)/10\relax]{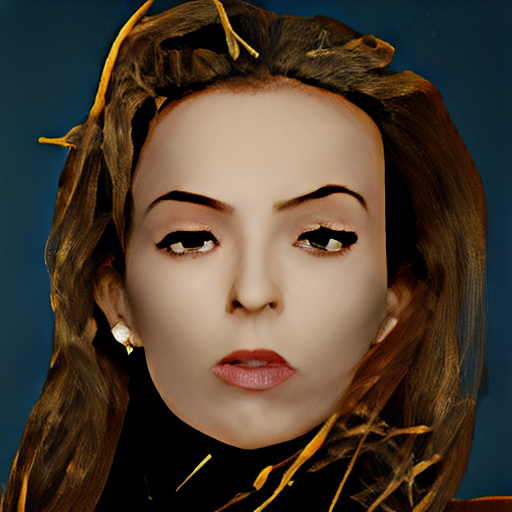} &
\includegraphics[width=\dimexpr(\linewidth-20\tabcolsep)/10\relax]{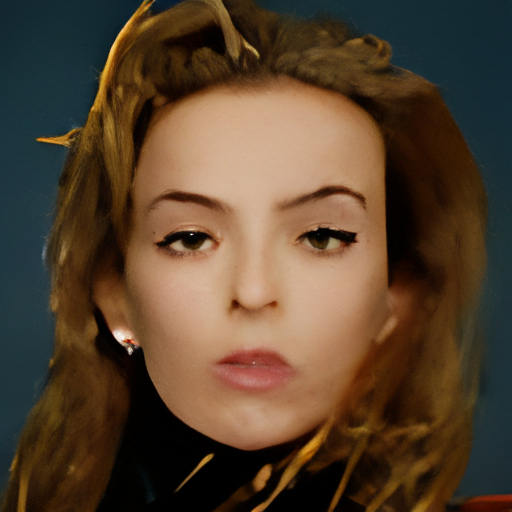} &
\includegraphics[width=\dimexpr(\linewidth-20\tabcolsep)/10\relax]{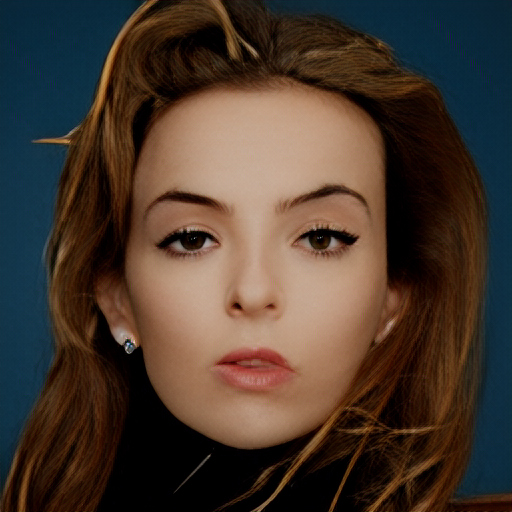} &
\includegraphics[width=\dimexpr(\linewidth-20\tabcolsep)/10\relax]{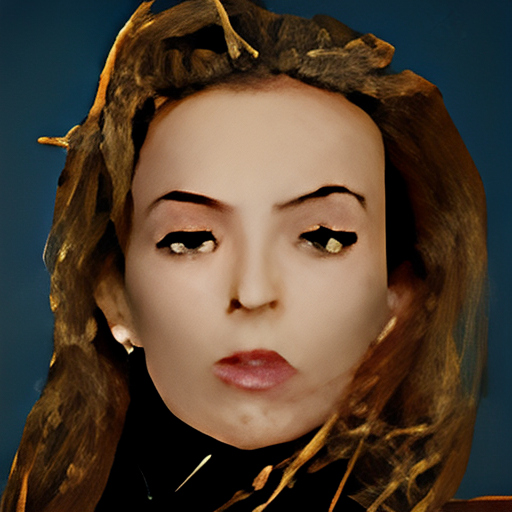} &
\includegraphics[width=\dimexpr(\linewidth-20\tabcolsep)/10\relax]{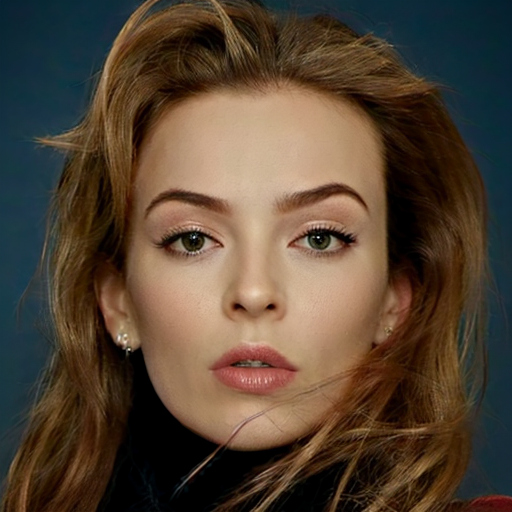} \\[0pt]
\includegraphics[width=\dimexpr(\linewidth-20\tabcolsep)/10\relax]{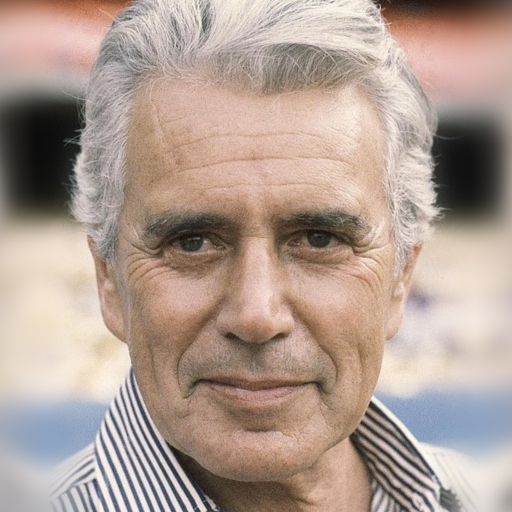} &
\includegraphics[width=\dimexpr(\linewidth-20\tabcolsep)/10\relax]{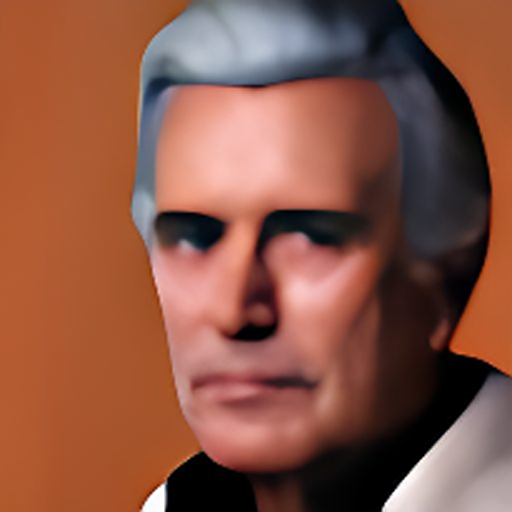} &
\includegraphics[width=\dimexpr(\linewidth-20\tabcolsep)/10\relax]{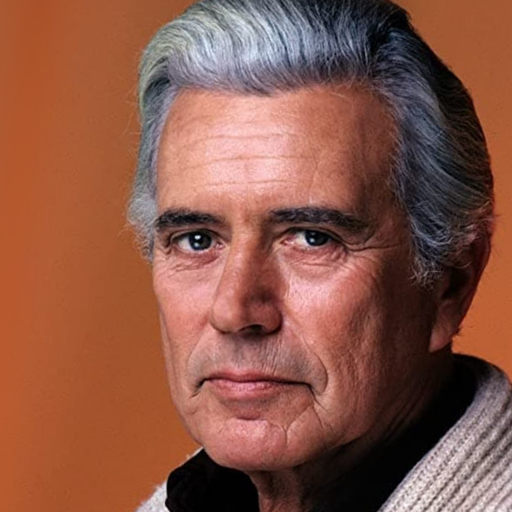} &
\includegraphics[width=\dimexpr(\linewidth-20\tabcolsep)/10\relax]{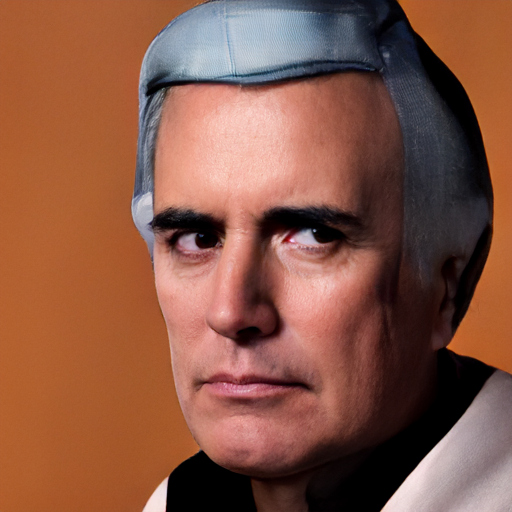} &
\includegraphics[width=\dimexpr(\linewidth-20\tabcolsep)/10\relax]{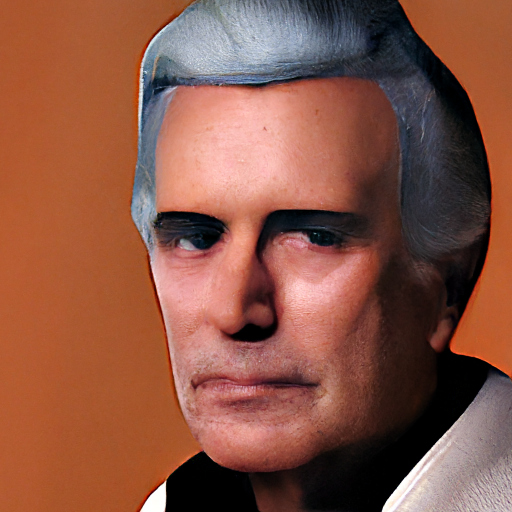} &
\includegraphics[width=\dimexpr(\linewidth-20\tabcolsep)/10\relax]{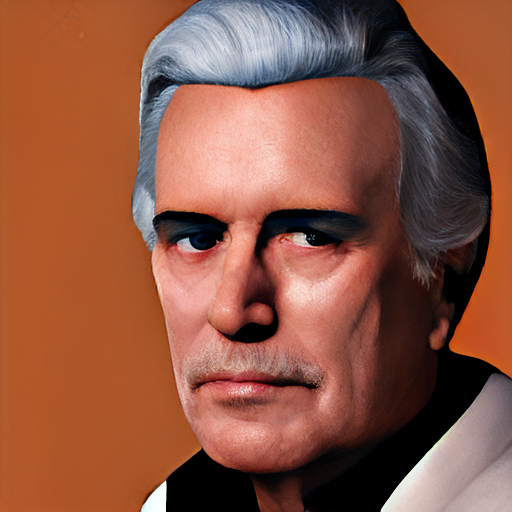} &
\includegraphics[width=\dimexpr(\linewidth-20\tabcolsep)/10\relax]{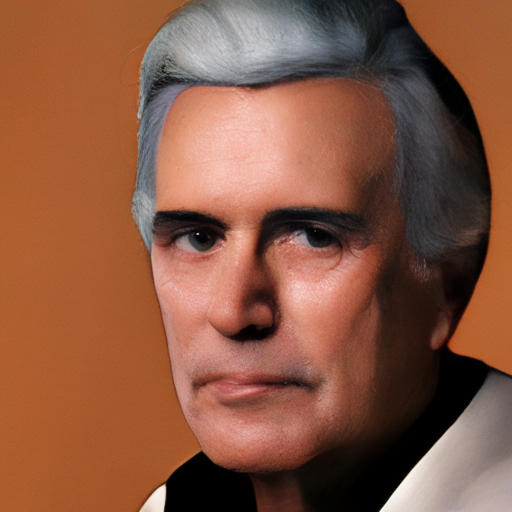} &
\includegraphics[width=\dimexpr(\linewidth-20\tabcolsep)/10\relax]{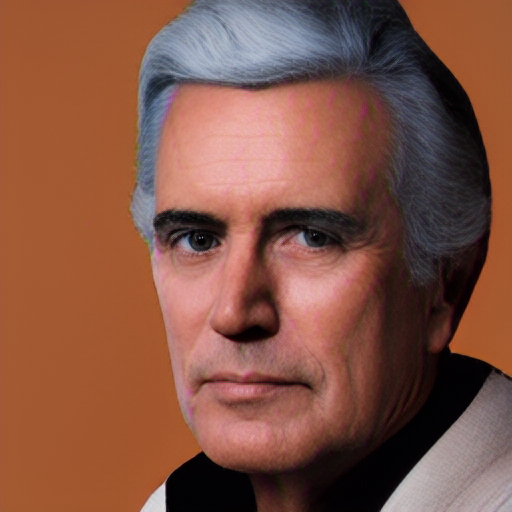} &
\includegraphics[width=\dimexpr(\linewidth-20\tabcolsep)/10\relax]{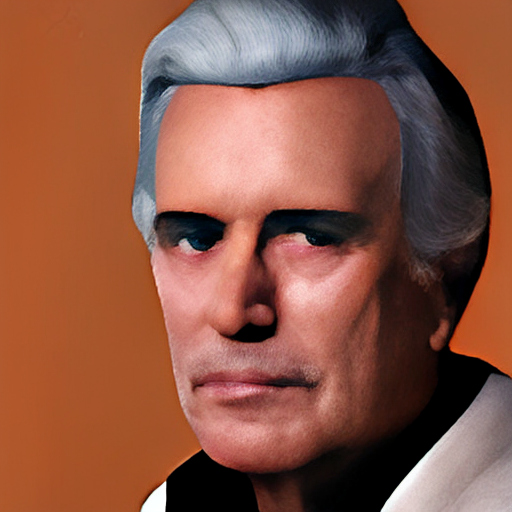} &
\includegraphics[width=\dimexpr(\linewidth-20\tabcolsep)/10\relax]{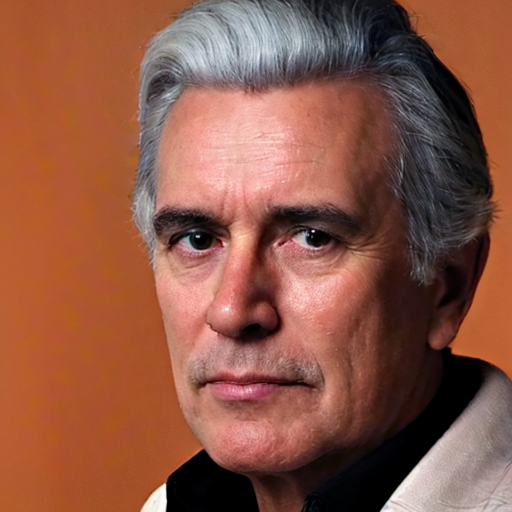} \\[-3pt]
\scriptsize Ref~(\text{ReFace}) & \scriptsize LQ & \scriptsize HQ & \scriptsize DAEFR & \scriptsize PMRF & \scriptsize OSDFace & \scriptsize ReF-LDM & \scriptsize InstantRestore & \scriptsize HonestFace & \scriptsize CloserFace \\[0.5pt]
\includegraphics[width=\dimexpr(\linewidth-20\tabcolsep)/10\relax]{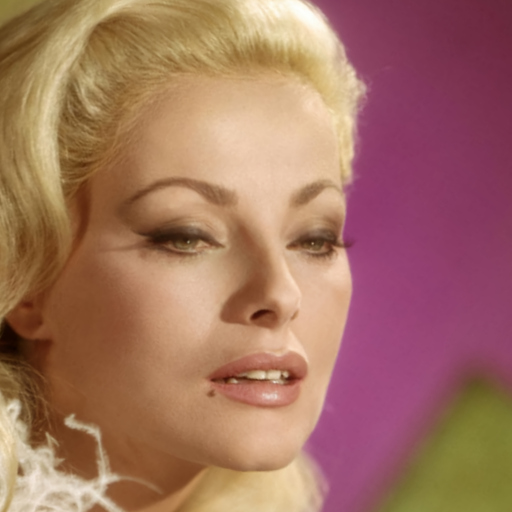} &
\includegraphics[width=\dimexpr(\linewidth-20\tabcolsep)/10\relax]{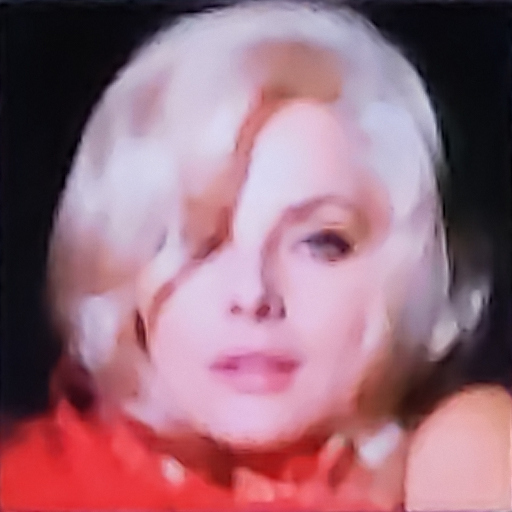} &
\includegraphics[width=\dimexpr(\linewidth-20\tabcolsep)/10\relax]{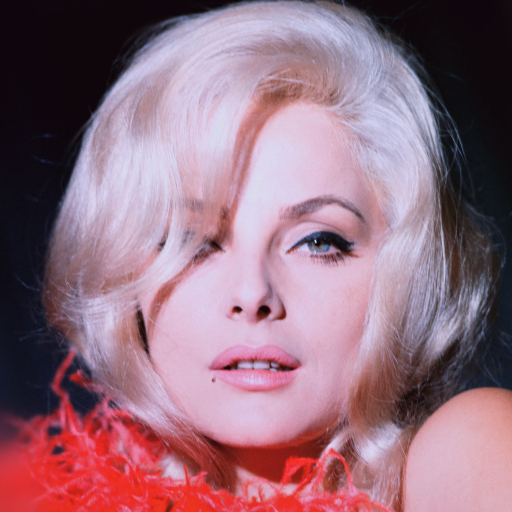} &
\includegraphics[width=\dimexpr(\linewidth-20\tabcolsep)/10\relax]{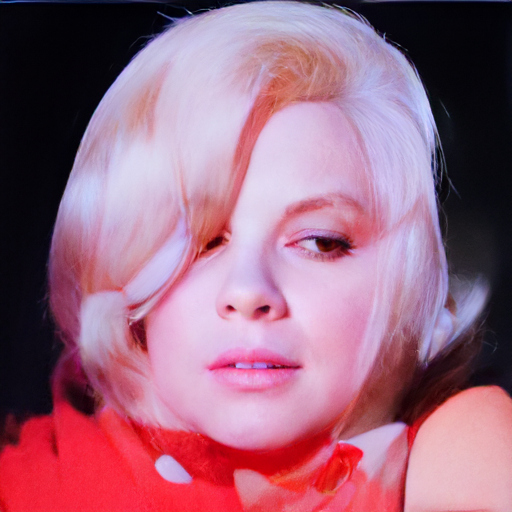} &
\includegraphics[width=\dimexpr(\linewidth-20\tabcolsep)/10\relax]{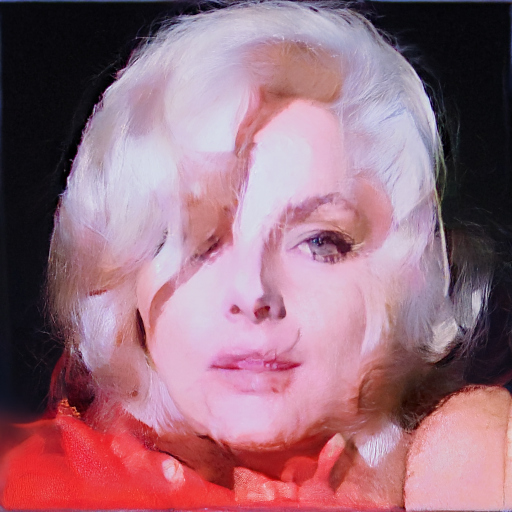} &
\includegraphics[width=\dimexpr(\linewidth-20\tabcolsep)/10\relax]{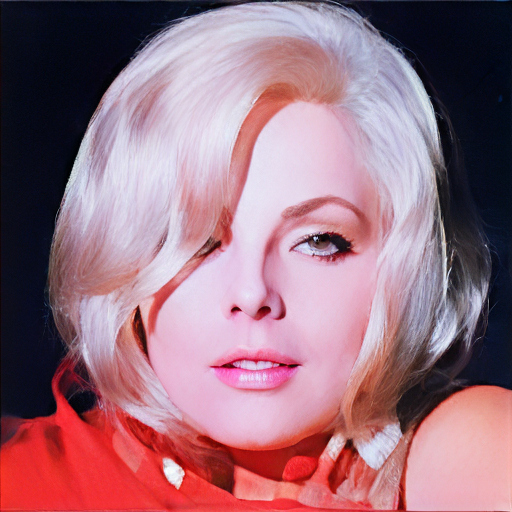} &
\includegraphics[width=\dimexpr(\linewidth-20\tabcolsep)/10\relax]{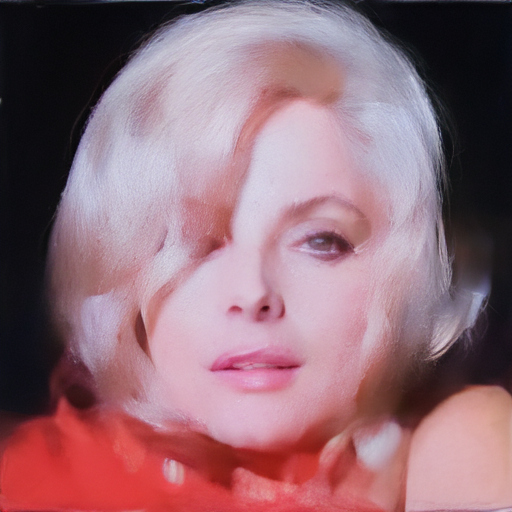} &
\includegraphics[width=\dimexpr(\linewidth-20\tabcolsep)/10\relax]{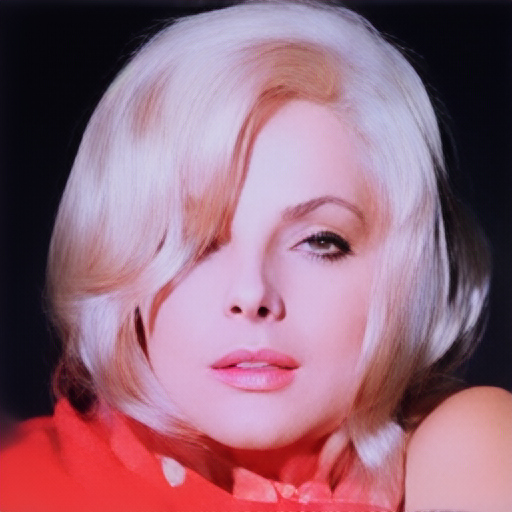} &
\includegraphics[width=\dimexpr(\linewidth-20\tabcolsep)/10\relax]{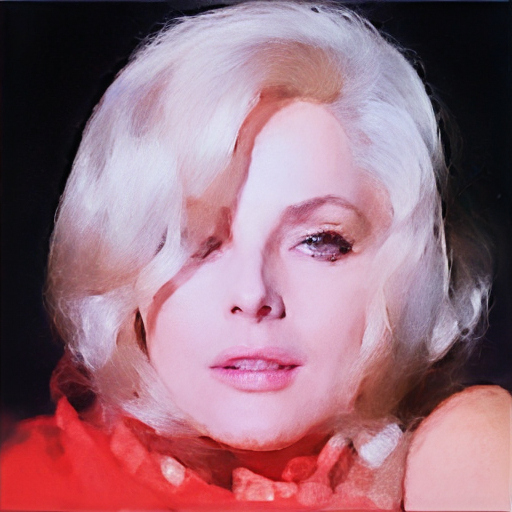} &
\includegraphics[width=\dimexpr(\linewidth-20\tabcolsep)/10\relax]{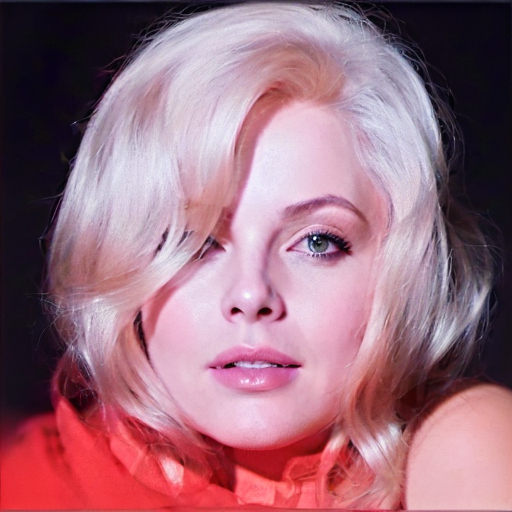} \\[0pt]
\includegraphics[width=\dimexpr(\linewidth-20\tabcolsep)/10\relax]{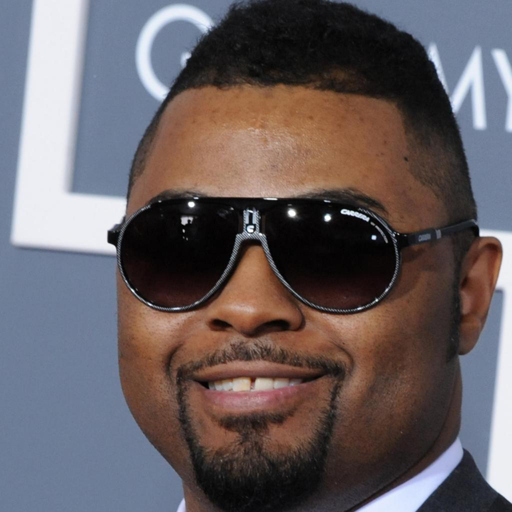} &
\includegraphics[width=\dimexpr(\linewidth-20\tabcolsep)/10\relax]{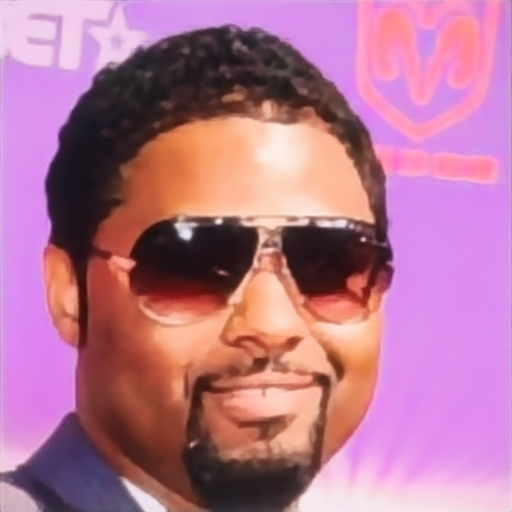} &
\includegraphics[width=\dimexpr(\linewidth-20\tabcolsep)/10\relax]{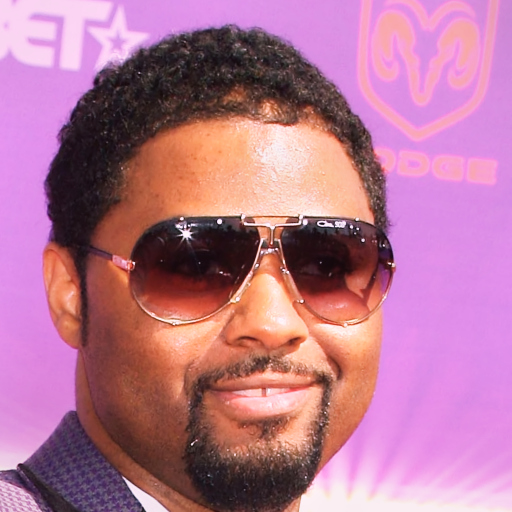} &
\includegraphics[width=\dimexpr(\linewidth-20\tabcolsep)/10\relax]{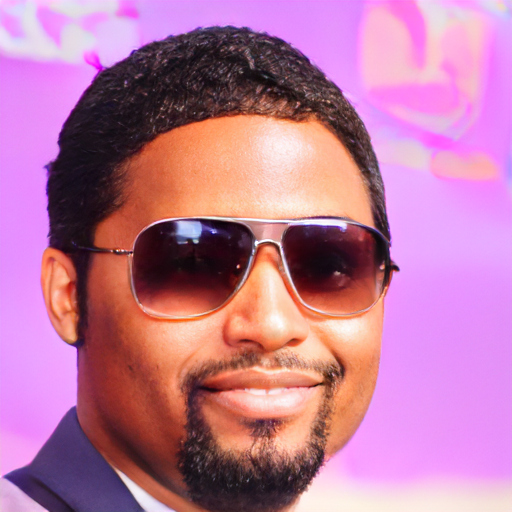} &
\includegraphics[width=\dimexpr(\linewidth-20\tabcolsep)/10\relax]{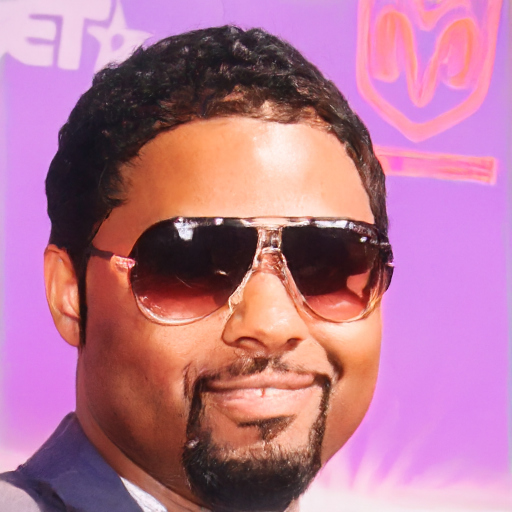} &
\includegraphics[width=\dimexpr(\linewidth-20\tabcolsep)/10\relax]{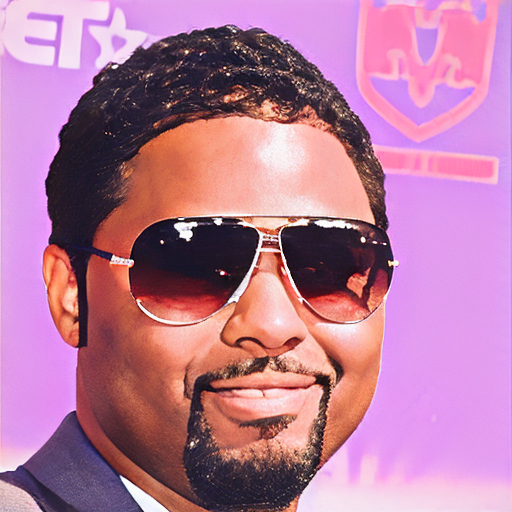} &
\includegraphics[width=\dimexpr(\linewidth-20\tabcolsep)/10\relax]{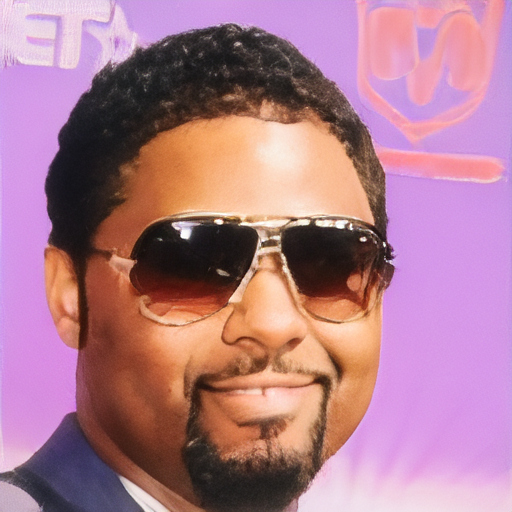} &
\includegraphics[width=\dimexpr(\linewidth-20\tabcolsep)/10\relax]{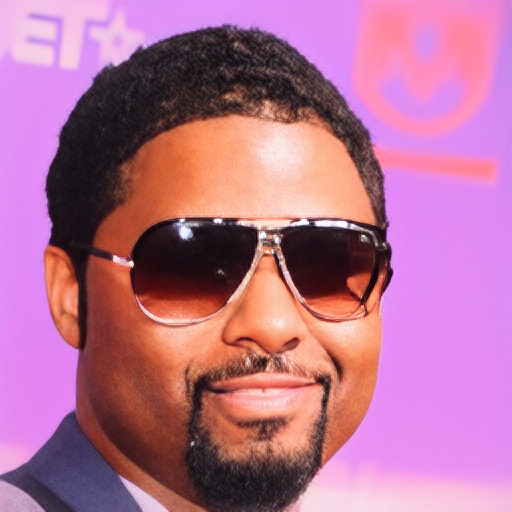} &
\includegraphics[width=\dimexpr(\linewidth-20\tabcolsep)/10\relax]{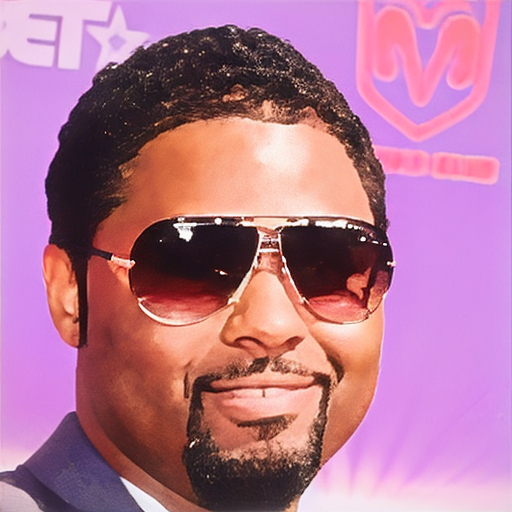} &
\includegraphics[width=\dimexpr(\linewidth-20\tabcolsep)/10\relax]{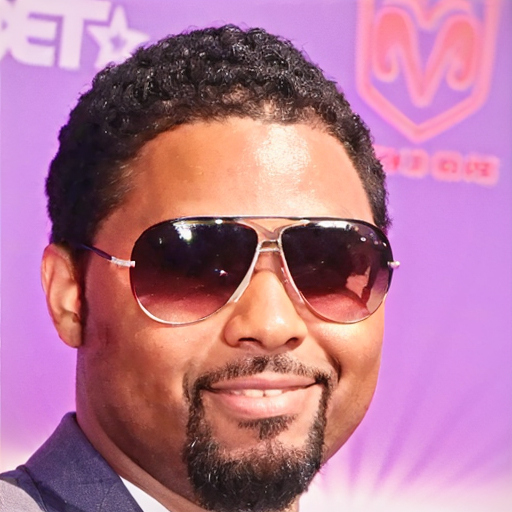} \\[-3pt]
\scriptsize Ref~(\text{AfarFace}) & \scriptsize LQ & \scriptsize HQ & \scriptsize DAEFR & \scriptsize PMRF & \scriptsize OSDFace & \scriptsize ReF-LDM & \scriptsize InstantRestore & \scriptsize HonestFace & \scriptsize CloserFace \\[0.5pt]
\includegraphics[width=\dimexpr(\linewidth-20\tabcolsep)/10\relax]{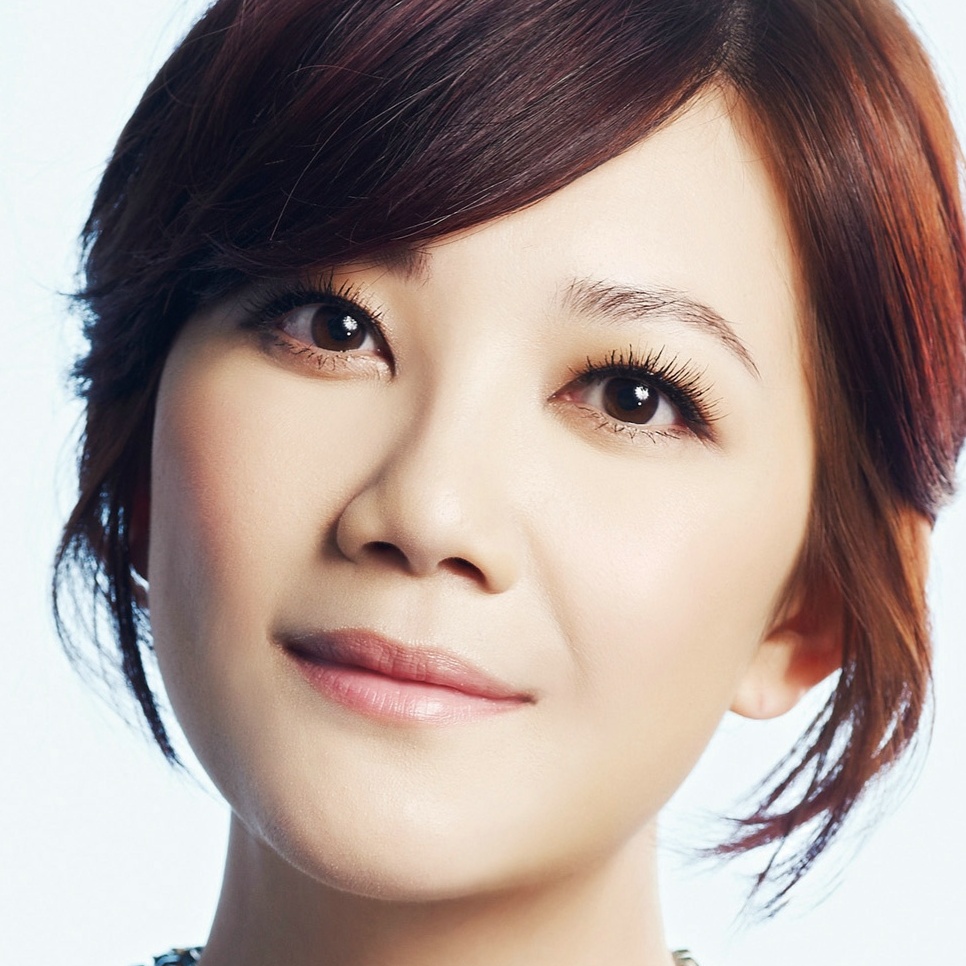} &
\includegraphics[width=\dimexpr(\linewidth-20\tabcolsep)/10\relax]{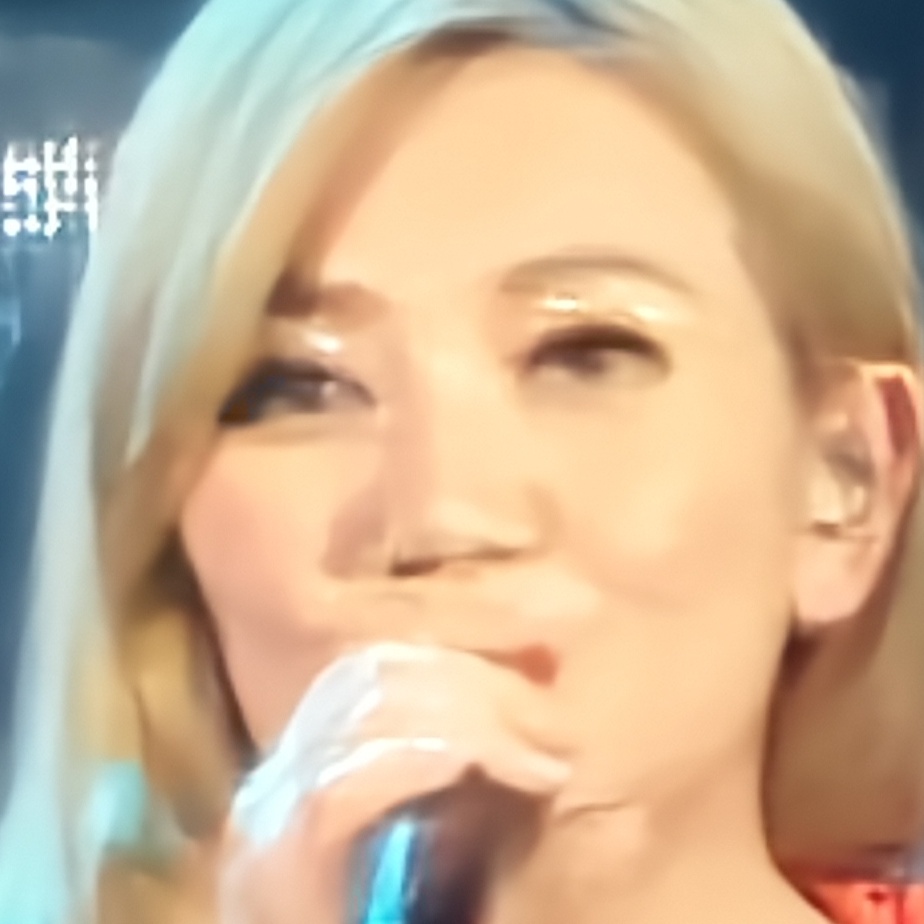} &
\includegraphics[width=\dimexpr(\linewidth-20\tabcolsep)/10\relax]{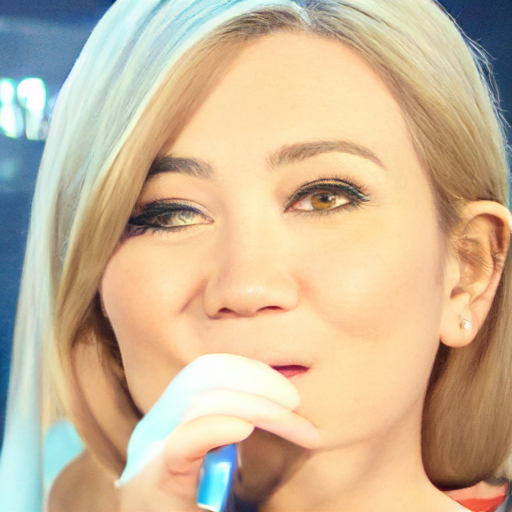} &
\includegraphics[width=\dimexpr(\linewidth-20\tabcolsep)/10\relax]{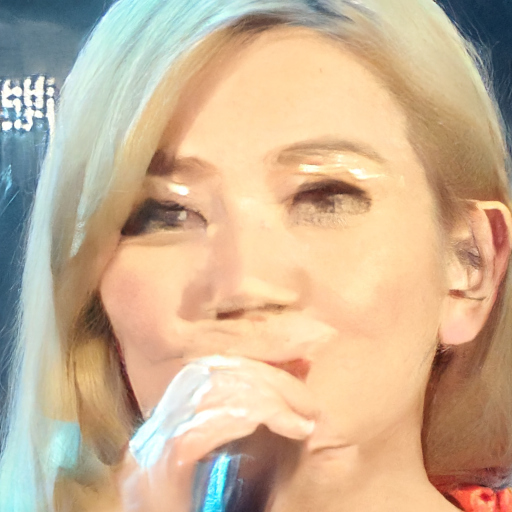} &
\includegraphics[width=\dimexpr(\linewidth-20\tabcolsep)/10\relax]{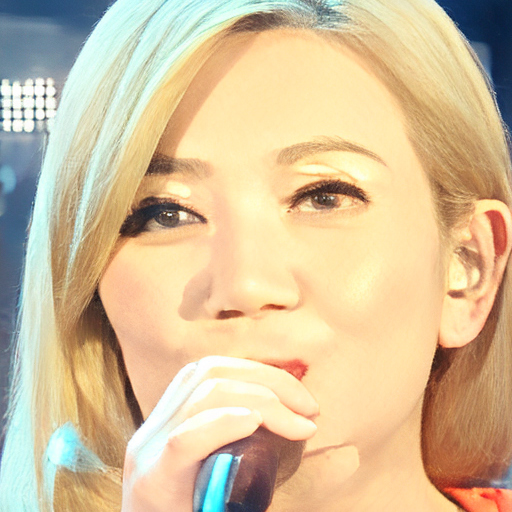} &
\includegraphics[width=\dimexpr(\linewidth-20\tabcolsep)/10\relax]{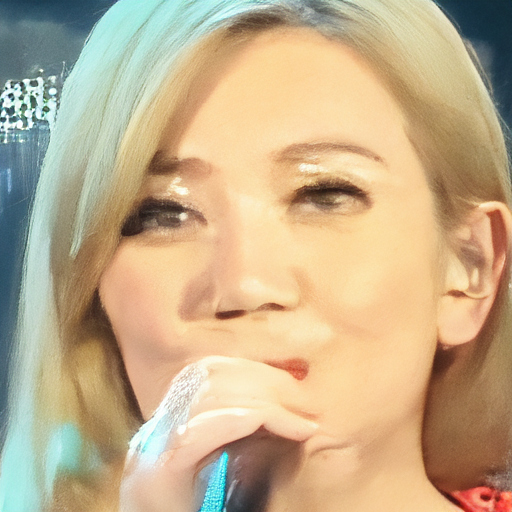} &
\includegraphics[width=\dimexpr(\linewidth-20\tabcolsep)/10\relax]{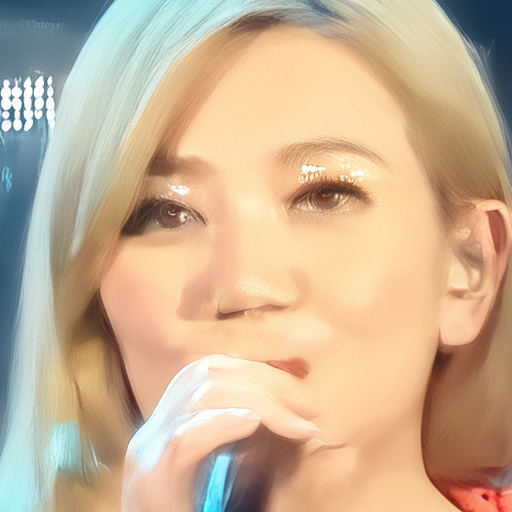} &
\includegraphics[width=\dimexpr(\linewidth-20\tabcolsep)/10\relax]{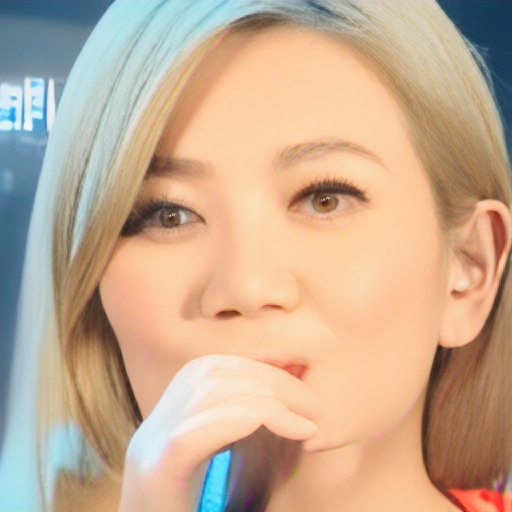} &
\includegraphics[width=\dimexpr(\linewidth-20\tabcolsep)/10\relax]{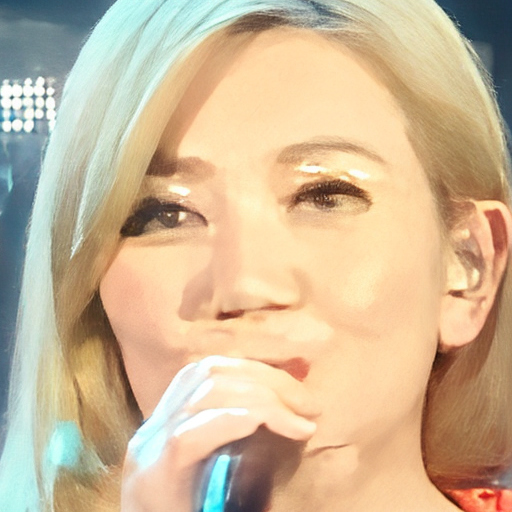} &
\includegraphics[width=\dimexpr(\linewidth-20\tabcolsep)/10\relax]{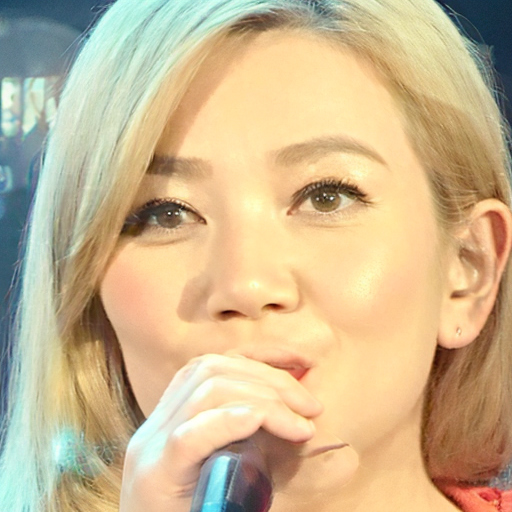} \\[0pt]
\includegraphics[width=\dimexpr(\linewidth-20\tabcolsep)/10\relax]{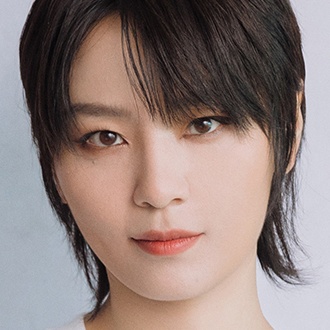} &
\includegraphics[width=\dimexpr(\linewidth-20\tabcolsep)/10\relax]{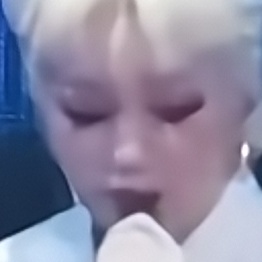} &
\includegraphics[width=\dimexpr(\linewidth-20\tabcolsep)/10\relax]{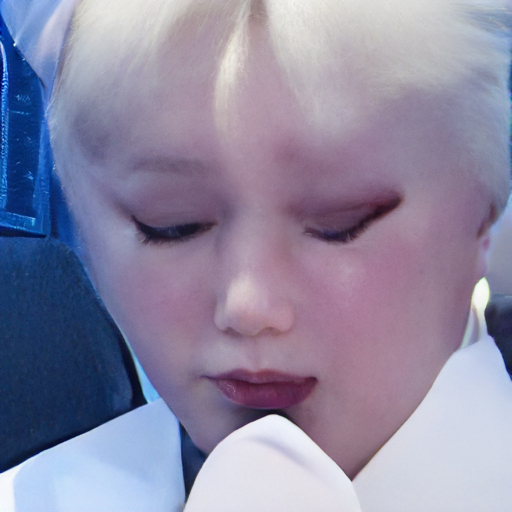} &
\includegraphics[width=\dimexpr(\linewidth-20\tabcolsep)/10\relax]{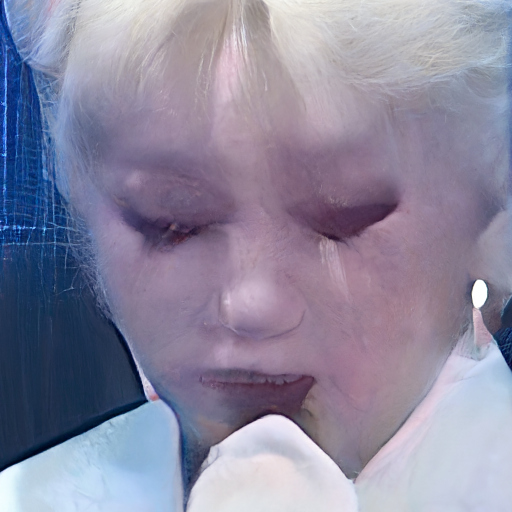} &
\includegraphics[width=\dimexpr(\linewidth-20\tabcolsep)/10\relax]{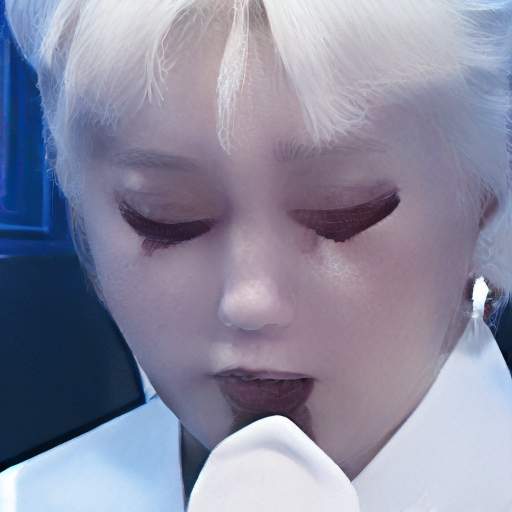} &
\includegraphics[width=\dimexpr(\linewidth-20\tabcolsep)/10\relax]{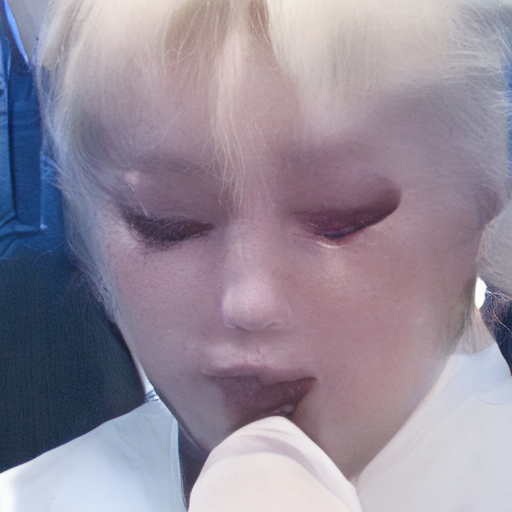} &
\includegraphics[width=\dimexpr(\linewidth-20\tabcolsep)/10\relax]{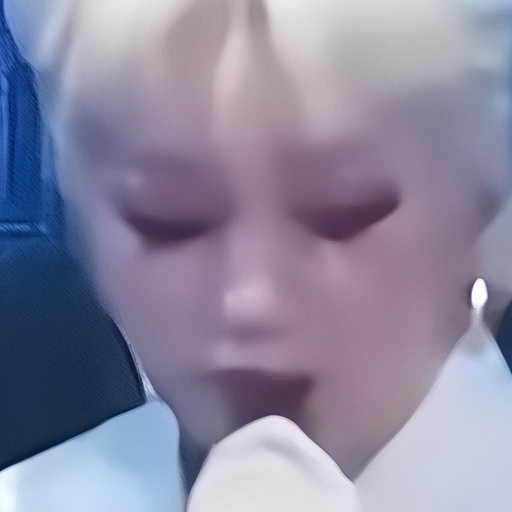} &
\includegraphics[width=\dimexpr(\linewidth-20\tabcolsep)/10\relax]{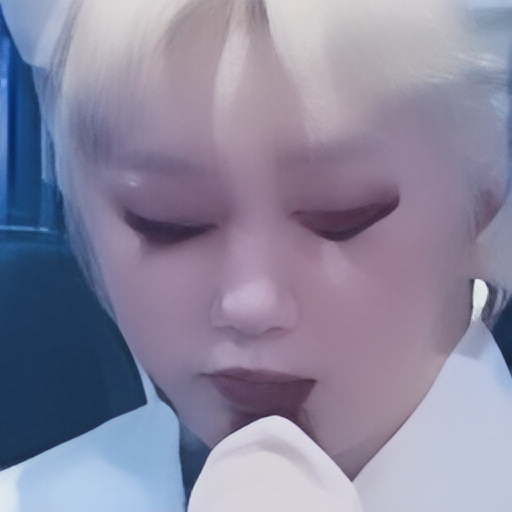} &
\includegraphics[width=\dimexpr(\linewidth-20\tabcolsep)/10\relax]{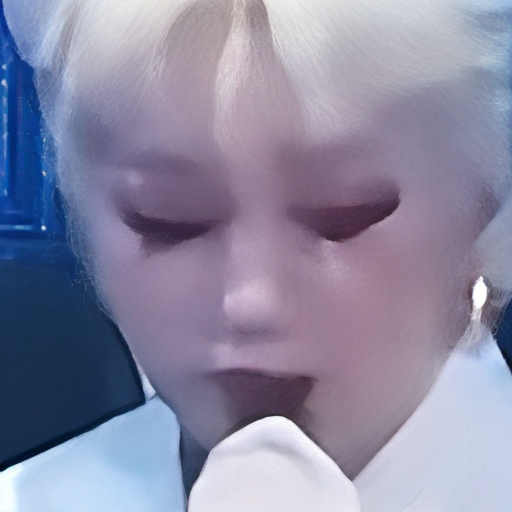} &
\includegraphics[width=\dimexpr(\linewidth-20\tabcolsep)/10\relax]{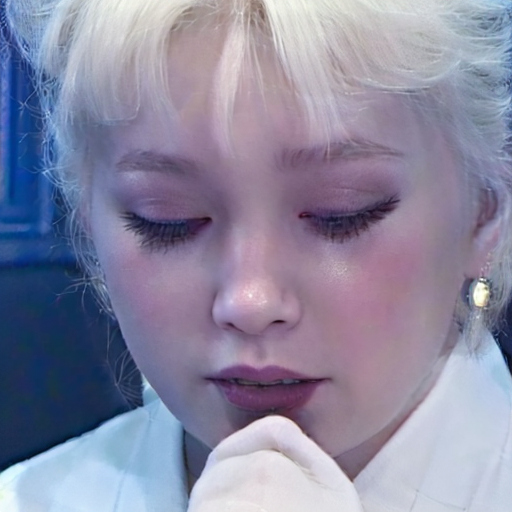} \\[-3pt]
\scriptsize Ref~(\text{Real-world}) & \scriptsize LQ & \scriptsize DAEFR & \scriptsize PMRF & \scriptsize OSDFace & \scriptsize ReF-LDM & \scriptsize FaceMe & \scriptsize InstantRestore & \scriptsize HonestFace & \scriptsize CloserFace
\end{tabular} \vspace{-3.5mm}
\caption{Qualitative comparison on CelebA-Test-Ref, ReFace-Test, AfarFace, and a real-world test set. CloserFace uses the ref variant.}\vspace{-5mm}
\label{fig:vis_celeba}
\end{figure*}

\begin{table*}[t]
\setlength{\arrayrulewidth}{0.5pt}
\setlength{\tabcolsep}{3pt}
\small
\centering
\caption{Quantitative comparison on AfarFace and a real-world test set. AfarFace GT images are color-calibrated using paired captures. Ref. indicates reference usage. Deg. denotes ArcFace angular distance in degrees. C-IQA and M-IQA denote CLIP-IQA+ and MANIQA, respectively. RCD is reported as a percentage. The best and second-best results within each dataset are highlighted in \textcolor{red}{red} and \textcolor{blue}{blue}.}\vspace{-3mm}
\begin{tabular}{c|l|cccccccc|ccc}
\toprule[0.15em]
\rowcolor{color2}
 & & \multicolumn{8}{c|}{AfarFace} & \multicolumn{3}{c}{Real-world} \\
\rowcolor{color2}
 \multicolumn{1}{l|}{\multirow{-2}{*}{Ref.}}&  \multicolumn{1}{l|}{\multirow{-2}{*}{Methods}} & DISTS$\downarrow$ & LPIPS$\downarrow$ & Deg.$\downarrow$ & LMD$\downarrow$ & RCD$\downarrow$ & C-IQA$\uparrow$ & TOPIQ$\uparrow$ & M-IQA$\uparrow$ & C-IQA$\uparrow$ & TOPIQ$\uparrow$ & M-IQA$\uparrow$ \\
\midrule[0.15em]
$\times$ & VQFR~\cite{gu2022vqfr} & 0.1520 & 0.2224 & 27.7082 & 1.9172 & 13.5055 & 0.7405 & 0.8088 & 0.5014 & 0.6980 & 0.7848 & 0.4727 \\
$\times$ & DAEFR~\cite{tsai2024daefr} & 0.1591 & 0.2427 & 43.1061 & 2.9403 & 8.4185 & \textcolor{blue}{0.7530} & 0.8223 & 0.5038 & 0.6981 & 0.7965 & 0.5057 \\
$\times$ & PMRF~\cite{ohayon2025pmrf} & 0.1502 & 0.2153 & 25.3803 & 1.8200 & 13.6201 & 0.6460 & 0.7098 & 0.4492 & 0.6240 & 0.6682 & 0.4225 \\
$\times$ & OSDFace~\cite{wang2024osdface} & 0.1712 & 0.2420 & 28.6037 & 2.0070 & 7.4668 & 0.7494 & 0.8240 & \textcolor{blue}{0.5836} & 0.7443 & \textcolor{blue}{0.8196} & 0.5724 \\
\midrule
$\checkmark$ & ASFFNet~\cite{li2020asffnet} & 0.1593 & 0.2367 & 32.0831 & 2.5598 & 15.5366 & 0.6907 & 0.7518 & 0.4480 & 0.6191 & 0.6960 & 0.4389 \\
$\checkmark$ & DMDNet~\cite{li2022dmdnet} & 0.1767 & 0.2444 & 27.3231 & 1.9605 & 8.0507 & 0.6988 & 0.7490 & 0.4942 & 0.6261 & 0.7339 & 0.4898 \\
$\checkmark$ & ReF-LDM~\cite{hsiao2024refldm} & 0.1614 & 0.2364 & 27.1528 & 1.9403 & 8.9797 & 0.7145 & 0.7934 & 0.5015 & 0.6682 & 0.7333 & 0.4717 \\
$\checkmark$ & FaceMe~\cite{liu2025faceme} & 0.1605 & 0.2113 & 25.3213 & 1.8089 & 13.9213 & 0.6949 & 0.7765 & 0.5318 & 0.6236 & 0.6985 & 0.5254 \\
$\checkmark$ & InstantRestore~\cite{zhang2025instantrestore} & 0.1530 & 0.2008 & 28.4147 & 1.9400 & 21.6362 & 0.7177 & 0.7912 & 0.4328 & 0.6502 & 0.7350 & 0.3837 \\
$\checkmark$ & HonestFace~\cite{wang2026honestface} & 0.1492 & 0.2062 & \textcolor{blue}{25.2741} & 1.8036 & 7.1443 & 0.7376 & 0.7794 & 0.5533 & 0.7267 & 0.7508 & 0.5458 \\
\midrule
$\times$ & CloserFace (ours) & \textcolor{blue}{0.1417} & \textcolor{blue}{0.1975} & 25.6402 & \textcolor{blue}{1.7855} & \textcolor{red}{2.6219} & 0.7476 & \textcolor{red}{0.8499} & 0.5722 & \textcolor{blue}{0.7456} & \textcolor{red}{0.8231} & \textcolor{blue}{0.6140} \\
$\checkmark$ & CloserFace (ours) & \textcolor{red}{0.1349} & \textcolor{red}{0.1916} & \textcolor{red}{25.2449} & \textcolor{red}{1.7615} & \textcolor{blue}{4.0389} & \textcolor{red}{0.7640} & \textcolor{blue}{0.8354} & \textcolor{red}{0.5876} & \textcolor{red}{0.7511} & 0.8085 & \textcolor{red}{0.6526} \\
\specialrule{0.15em}{0pt}{0pt}
\end{tabular} \vspace{-3.5mm}

\label{tab:real_phone_comparison}
\end{table*}

\subsection{Main results}
\vspace{-2mm}
\paragraph{Quantitative comparisons.}
As shown in Table~\ref{tab:main_comparison}, reference-free CloserFace outperforms all compared methods, including reference-based ones, in perceptual reconstruction, identity preservation, and structural fidelity. Reference conditioning further improves restoration, achieving the best results on six and seven metrics on ReFace-Test and CelebA-Test-Ref, respectively. On AfarFace, Tab.~\ref{tab:real_phone_comparison} shows that the reference-based model leads on six of eight metrics, while the reference-free model achieves the lowest RCD and highest TOPIQ. Both variants yield substantially lower RCD than all compared methods, indicating improved recovery from texture smearing in partially restored face images. On the real-world set, the reference-based model achieves the highest CLIP-IQA+ and MANIQA, while the reference-free model leads in TOPIQ.

\vspace{-3mm}
\paragraph{Qualitative comparisons.}
Fig.~\ref{fig:vis_celeba} presents visual comparisons on all four test sets. Some methods recover clear contours but retain flat color patches or introduce grainy textures and abrupt tonal transitions. CloserFace better addresses these effects, reconstructing continuous shading around the cheeks, nose, and eyes. It also generates more natural skin details and finer hair textures. On CelebA-Test-Ref and ReFace-Test, these improvements appear in facial contours, wrinkles, and fine facial features. On AfarFace and concert images, our model corrects patchy appearances left by on-device processing. In comparison, OSDFace and HonestFace retain visible color patches in some examples, while PMRF and ReF-LDM produce unnatural grainy textures in others. CloserFace enriches local details while maintaining the overall facial layout, producing more natural and realistic faces under severe texture smearing.

\subsection{Ablation}
\vspace{-1mm}
\paragraph{Restoration-augmented degradations.}
We evaluate restoration processing in data synthesis by comparing models trained with and without this step, while retaining global and local guidance. As shown in Table~\ref{tab:afarface_ablation}, removing restoration processing worsens all five metrics on AfarFace. DISTS increases from 0.1417 to 0.1866, and LPIPS from 0.1975 to 0.2493. This suggests that exposure to partially restored samples helps the model handle processing effects underrepresented in conventional degradation synthesis. Fig.~\ref{fig:degradation_ablation} shows a real-world concert example. Without restoration-augmented degradations, the model sharpens the contours but leaves flat regions and abrupt boundaries around the eyes, nose, and mouth. With restoration-augmented degradations, the restored face shows smoother shading and finer hair and eye details. Together, these results support incorporating restoration processing into degradation synthesis for processed real-world inputs.

\vspace{-2.5mm}
\paragraph{Dual-granularity visual guidance (DGVG).}
We evaluate global, local, and combined guidance on AfarFace. All variants use restoration-augmented degradations. Without global or local guidance, learnable prompt embeddings are used. As shown in Table~\ref{tab:afarface_ablation}, global guidance improves CLIP-IQA+ and TOPIQ over the baseline, while local guidance reduces the ArcFace angular distance and improves both no-reference scores. Combining both improves all five metrics over the learnable-prompt baseline. The combined guidance reduces ArcFace angular distance, measured in degrees, from 26.1310 to 25.6402 and raises the TOPIQ score from 0.8370 to 0.8499 over the baseline. It achieves the best DISTS, LPIPS, ArcFace angular distance, and TOPIQ among the variants, while global guidance alone obtains the highest CLIP-IQA+. These results indicate that global and local prompts provide complementary information.

\begin{table}[t]
\setlength{\tabcolsep}{2.2pt}
\footnotesize
\centering
\caption{Ablation study on AfarFace. Learnable prompt embeddings replace global and local conditions when both are absent. Rest. indicates the use of restoration-augmented degradations.}\vspace{-3mm}
\begin{tabular}{c|cc|ccccc}
\toprule[0.15em]
\rowcolor{color2}
Rest. & Global & Local & DISTS$\downarrow$ & LPIPS$\downarrow$ & Deg.$\downarrow$ & C-IQA$\uparrow$ & TOPIQ$\uparrow$ \\
\midrule[0.15em]
 & $\checkmark$ & $\checkmark$ & 0.1866 & 0.2493 & 28.6155 & 0.7341 & 0.8103 \\
$\checkmark$ &  &  & \textcolor{blue}{0.1422} & \textcolor{blue}{0.1976} & 26.1310 & 0.7463 & 0.8370 \\
$\checkmark$ & $\checkmark$ &  & 0.1442 & 0.1997 & 26.4406 & \textcolor{red}{0.7520} & \textcolor{blue}{0.8461} \\
$\checkmark$ &  & $\checkmark$ & 0.1423 & 0.1987 & \textcolor{blue}{26.0208} & 0.7469 & 0.8378 \\
\midrule
$\checkmark$ & $\checkmark$ & $\checkmark$ & \textcolor{red}{0.1417} & \textcolor{red}{0.1975} & \textcolor{red}{25.6402} & \textcolor{blue}{0.7476} & \textcolor{red}{0.8499} \\
\specialrule{0.15em}{0pt}{0pt}
\end{tabular} \vspace{-2.5mm}

\label{tab:afarface_ablation}
\end{table}

\begin{figure}[t]
    \centering
    \setlength{\tabcolsep}{0pt}{\scriptsize
    \begin{tabular}{@{}c@{\hspace{3pt}}c@{\hspace{3pt}}c@{}}
    \includegraphics[width=0.31\linewidth]{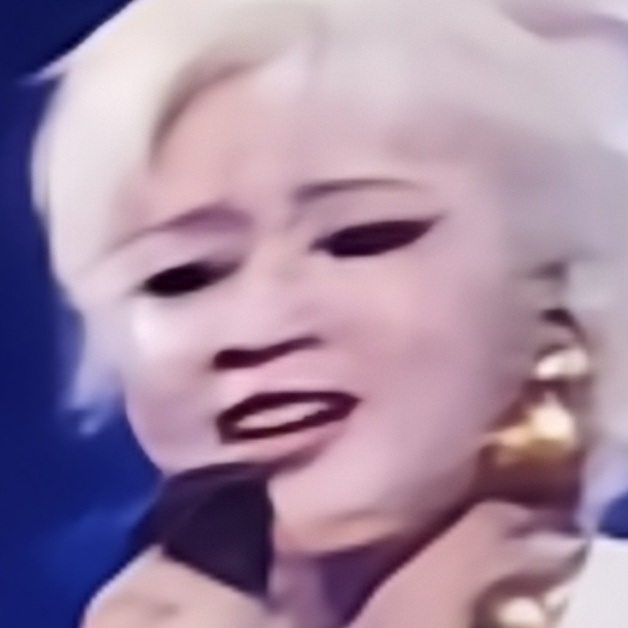} &
    \includegraphics[width=0.31\linewidth]{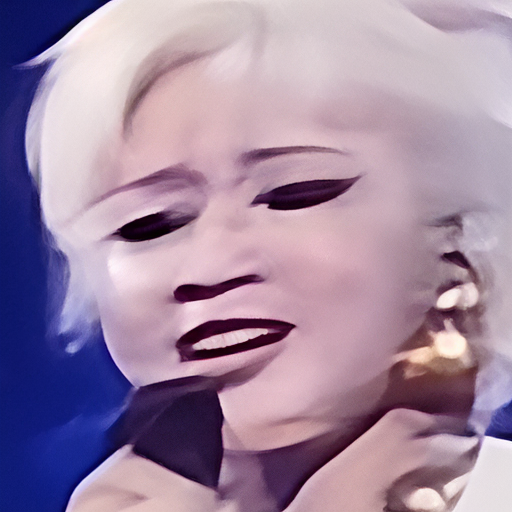} &
    \includegraphics[width=0.31\linewidth]{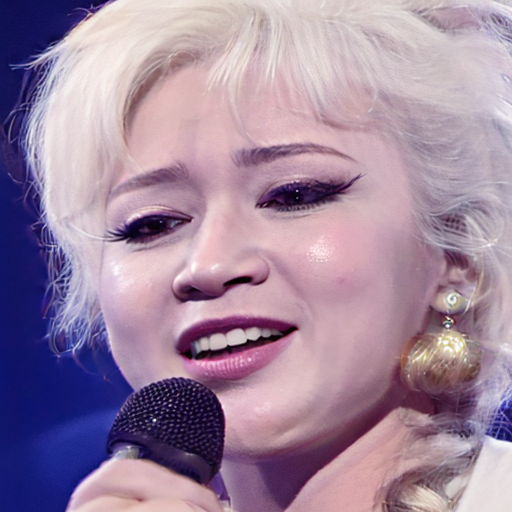} \\[-1pt]
        LQ & w/o Rest. & w/ Rest.
    \end{tabular}} \vspace{-3mm}
    \caption{Visual ablation of restoration-augmented degradations. Rest. denotes restoration processing in training data synthesis.}\vspace{-4mm}
    \label{fig:degradation_ablation}
\end{figure}

\vspace{-3mm}
\section{Conclusion}
\vspace{-1mm}
We propose CloserFace, a one-step diffusion framework for real-world face restoration. Our restoration-augmented degradations incorporate lightweight restoration to model texture smearing and processing artifacts in partially restored inputs. Dual-granularity visual guidance (DGVG) combines global structural and appearance cues with local patch information. An additive reference branch enables a shared backbone to support restoration with or without references. We construct AfarFace, a paired smartphone test set covering real imaging and on-device processing conditions. Experiments on existing benchmarks, AfarFace, and real-world captures demonstrate improved texture recovery and more natural facial details. We hope AfarFace and CloserFace facilitate research on realistic face restoration under complex imaging and processing degradations.

{
    \small
    \bibliographystyle{ieeenat_fullname}
    \bibliography{main}
}

\end{document}